\documentclass[10pt,journal,compsoc]{IEEEtran}

\usepackage{amsmath,amssymb}
\usepackage{graphicx}
\usepackage{overpic}
\usepackage[caption=false,font=normalsize,labelfont=sf,textfont=sf]{subfig}
\usepackage{algorithmic}

\usepackage{array}
\usepackage{tabularx}
\usepackage{booktabs}
\usepackage{multirow}
\usepackage{makecell}
\usepackage[table,dvipsnames]{xcolor}
\newcolumntype{Y}{>{\centering\arraybackslash}X}
\newcolumntype{Z}[1]{>{\hsize=#1\hsize\centering\arraybackslash}X}
\newcolumntype{N}[1]{>{\setbox0\hbox{#1}\hbox to\wd0\bgroup\hfil}c<{\egroup}}
\newcolumntype{E}[1]{>{\columncolor{white}[\tabcolsep][0pt]\setbox0\hbox{#1}\hbox to\wd0\bgroup\hfil}c<{\egroup}}
\newcommand{\grouplast}[2]{\multicolumn{#1}{@{\hskip\cmidrulekern}c@{}}{#2}}
\AddToHook{env/table/begin}{\renewcommand{\arraystretch}{1.1}}
\AddToHook{env/table*/begin}{\renewcommand{\arraystretch}{1.1}}
\makeatletter
\def\@IEEEtablecaptionsepspace{\vskip 2.5pt\relax}
\def\@IEEEfigurecaptionsepspace{\vskip 1.15pt\relax}
\makeatother
\usepackage[nocompress]{cite}
\usepackage{anyfontsize}
\usepackage{ragged2e}
\usepackage{verbatim}

\definecolor{mygray}{gray}{.92}
\definecolor{myRed}{RGB}{219, 68, 55}
\definecolor{myGreen}{RGB}{15, 157, 88}
\definecolor{myBlue}{RGB}{66, 133, 244}
\definecolor{cvprblue}{rgb}{0.21,0.49,0.74}

\def\ourmodel{GLCNet+}
\def\ourmodelconf{GLCNet}
\def\beforelora{$^{\sharp}$}
\def\ourdataset{MovieNet-PS}
\AtBeginDocument{\exhyphenpenalty=1000 \doublehyphendemerits=1000000 }
\AtBeginDocument{\clubpenalty=10000 \widowpenalty=10000 \displaywidowpenalty=150 }
\usepackage{etoolbox}
\patchcmd{\section}{\scshape}{\scshape\raggedright}{}{}
\patchcmd{\subsection}{\bfseries}{\bfseries\raggedright}{}{}
\patchcmd{\subsubsection}{\itshape}{\itshape\raggedright}{}{}
\makeatletter
\def\@IEEEBIOskipN{16pt}
\expandafter\patchcmd\csname\string\IEEEbiography\endcsname{plus 1fil}{}{}{\PackageError{preamble}{biography gap not patched}{}}
\makeatother

\def\ie{\emph{i.e.}}

\usepackage[pagebackref,breaklinks,colorlinks,linkcolor=cvprblue,citecolor=cvprblue,urlcolor=black]{hyperref}
\usepackage[capitalize]{cleveref}
\crefname{section}{\S}{\S\S}
\Crefname{section}{\S}{\S\S}
\crefformat{section}{\S#2#1#3}
\Crefformat{section}{\S#2#1#3}
\crefformat{subsection}{\S#2#1#3}
\Crefformat{subsection}{\S#2#1#3}
\crefformat{subsubsection}{\S#2#1#3}
\Crefformat{subsubsection}{\S#2#1#3}
\crefmultiformat{section}{\S\S#2#1#3}{ and~#2#1#3}{, #2#1#3}{, and~#2#1#3}
\Crefmultiformat{section}{\S\S#2#1#3}{ and~#2#1#3}{, #2#1#3}{, and~#2#1#3}
\crefmultiformat{subsection}{\S\S#2#1#3}{ and~#2#1#3}{, #2#1#3}{, and~#2#1#3}
\Crefmultiformat{subsection}{\S\S#2#1#3}{ and~#2#1#3}{, #2#1#3}{, and~#2#1#3}
\crefmultiformat{subsubsection}{\S\S#2#1#3}{ and~#2#1#3}{, #2#1#3}{, and~#2#1#3}
\Crefmultiformat{subsubsection}{\S\S#2#1#3}{ and~#2#1#3}{, #2#1#3}{, and~#2#1#3}
\Crefname{figure}{Fig.}{Figs.}
\crefrangeformat{figure}{Figs.~#3#1#4--#5#2#6}
\Crefrangeformat{figure}{Figs.~#3#1#4--#5#2#6}
\crefformat{equation}{(#2#1#3)}

\begin{document}
\bstctlcite{IEEEexample:BSTcontrol}

\title{Contextual Person Search\\ with Extended Identity}

\author{
    Peng Zheng,
    Jie Qin,
    Yichao Yan,
    Xiaogang Cheng,
    Nicu Sebe
\IEEEcompsocitemizethanks{
\IEEEcompsocthanksitem Peng Zheng and Nicu Sebe are with the Department of Information Engineering and Computer Science, University of Trento, Trento 38123, Italy.
\IEEEcompsocthanksitem Jie Qin is with the College of Artificial Intelligence, Nanjing University of Aeronautics and Astronautics, Nanjing 211106, Jiangsu, China (e-mail: \mbox{jie.qin@nuaa.edu.cn}).
\textit{(Corresponding author: Jie Qin.)}
\IEEEcompsocthanksitem Yichao Yan is with the MoE Key Lab of Artificial Intelligence, AI Institute, Shanghai Jiao Tong University, Shanghai 200240, China.
\IEEEcompsocthanksitem Xiaogang Cheng is with the School of Telecommunications and Information Engineering, Nanjing University of Posts and Telecommunications, Nanjing 210003, China.
}%
}

\markboth{IEEE TRANSACTIONS ON PATTERN ANALYSIS AND MACHINE INTELLIGENCE}%
{Zheng \MakeLowercase{\textit{et al.}}: Contextual Person Search with Extended Identity}

\IEEEtitleabstractindextext{%
\begin{abstract}
Person search localizes and identifies a query person in uncropped frames.
Most methods represent the identity of a person by one pooled feature of its detection box, although evidence of identity also lies in the context around the box and in the detail within it.
Built on a DINOv3 backbone with low-rank adaptation, \ourmodel{} uses this context and detail to extend the identity embedding of each person; we call the result its extended identity.
Group context, redesigned as a test-time set kernel without learnable parameters, tells look-alikes apart by their companions.
Multi-part matching, a new module, fine-tunes two more DINOv3 blocks on the tokens of each person box and compares the detail within it part by part.
Identity context trains the embedding against a memory of the training identities, exposing it to how each identity varies.
From our earlier work, \ourmodelconf{}, we retain scene context (where the person is), the idea of group context, and our large-scale movie benchmark, \ourdataset{}.
\ourmodel{} achieves 75.9 mAP on PRW, 98.5 on CUHK-SYSU, and 61.4 on \ourdataset{}, against 62.0, 97.8, and 47.3 for the strongest previous methods in our comparison.
Code is available at \url{https://github.com/ZhengPeng7/GLCNet-Plus}.
\end{abstract}
}

\maketitle
\IEEEdisplaynontitleabstractindextext
\IEEEpeerreviewmaketitle

\IEEEraisesectionheading{\section{Introduction}\label{sec:introduction}}

\IEEEPARstart{P}{erson} search~\cite{OIM,PRW} retrieves a query person, specified by one ground-truth (GT) box in a frame, from a gallery of uncropped frames.
It couples pedestrian detection with person re-identification (re-ID): every gallery person has to be localized before it can be matched~\cite{PS_survey_2021}.
The task is hard because one person appears under different poses, scales, and occlusions and, in movies, in different clothes; different persons can look alike; and the query is a GT box whereas the gallery boxes come from a detector.

Most methods address these difficulties inside the person box.
Two-step methods~\cite{MGTS,CLSA,RDLR,IGPN,TCTS} pass the detected crops to a separate re-ID network, and one-step methods~\cite{OIM,NAE,SeqNet,AlignPS,PSTR,COAT} share one backbone between the two sub-tasks; in both families the embedding typically describes only what lies inside the box.
A smaller body of work steps outside it, using scene-level cues to narrow or re-weight the search~\cite{NeuralPS,RCAA,GFN} or matching the persons that co-occur with the query and the candidate, with a learned graph~\cite{CTXG} or with context bipartite graph matching (CBGM) at test time~\cite{SeqNet}.
These efforts mostly address one source of evidence at a time, through dedicated learned modules or matching procedures, on convolutional backbones trained end-to-end.
Our earlier global-local context network, \ourmodelconf{}~\cite{GLCNet}, learned scene (global) and group (local) features with two context encoders.
\begin{figure}[!t]
\centering
\includegraphics[width=\linewidth]{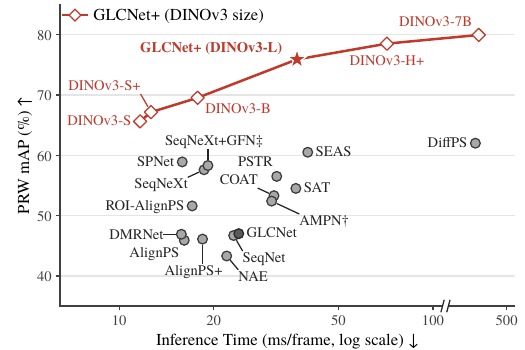}
\caption{\textbf{Comparison with previous methods.} Inference times measured by us in each method's precision; $^{\dagger}$: with CBGM~\cite{SeqNet}; $^{\ddagger}$: added test-time re-scoring.}
\label{fig:comparison}
\end{figure}
\Cref{fig:comparison} places several previous methods with released code by PRW accuracy and inference time, next to the model of this paper on different backbone sizes.

\begin{figure*}[!t]
\centering
\includegraphics[width=\linewidth]{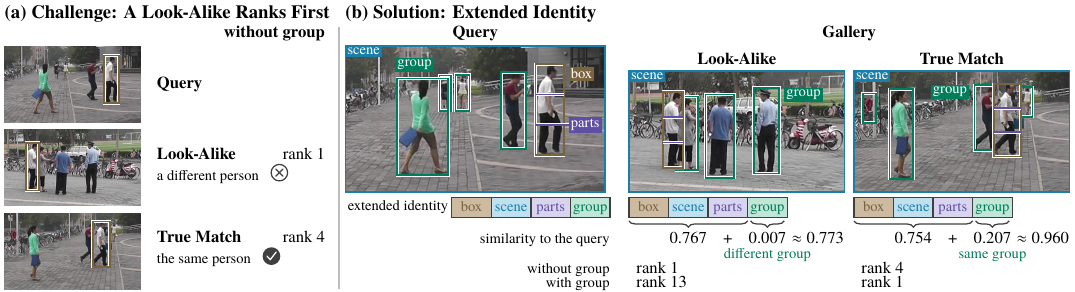}
\caption{\textbf{Challenge and solution.} Without group context, a look-alike outranks the true match; the people around the true match, mostly those around the query, lift it to the top (PRW~\cite{PRW} frames, cropped; ranks and similarities by \ourmodel{}).}
\label{fig:challenge_and_solution}
\end{figure*}
We start from a different premise: a box is a convenient unit for detection, but not the boundary of the evidence about identity.
We therefore use the context around the box and the detail inside it to extend the identity embedding of a person beyond the pooled feature of its box, and call the longer embedding its \emph{extended identity}.
Around the box, the scene shows where the person is and the other people in the frame show whom the person is with; inside the box, the tokens of the backbone keep the detail of the body that a single pooled vector discards.
Each of the three adds descriptors of its own to the embedding.
The extended identity thus serves as a blueprint of the target person, against which every gallery detection is matched.
Beyond the frame, the training set shows how each identity varies across frames, which a mini-batch of a few frames cannot expose; a memory of the identities, kept across training steps, supervises the identity embedding during training.
In \cref{fig:challenge_and_solution}(a), a different person dressed like the query is the top match without group context, ahead of the true match; with the extended identity (\cref{fig:challenge_and_solution}(b)), the people around the true match, most of whom also appear around the query, lift it to rank 1.
Such evidence counts most when another person covers much of the box of the query (\cref{sec:exp_qual}).

Vision foundation models change the starting point of this problem without solving it.
A self-supervised vision transformer~\cite{ViT} such as DINOv3~\cite{DINOv3} delivers dense patch features that transfer without fine-tuning, and person search has begun to draw on broader pre-training~\cite{SOLIDER,PretrainPS,DiffPS}.
Yet the base model of our study, the frozen first 17 blocks of DINOv3-L followed by a two-stage detection head and one pooled embedding per person, reaches 56.28 mAP on PRW, below the 62.0 of the strongest previous method in our comparison, DiffPS~\cite{DiffPS} (\cref{sec:experiments}), which reports at most 41.5 with frozen DINOv2~\cite{DINOv2} backbones in its own framework.

\begin{figure*}[!t]
\centering
\includegraphics[width=\linewidth]{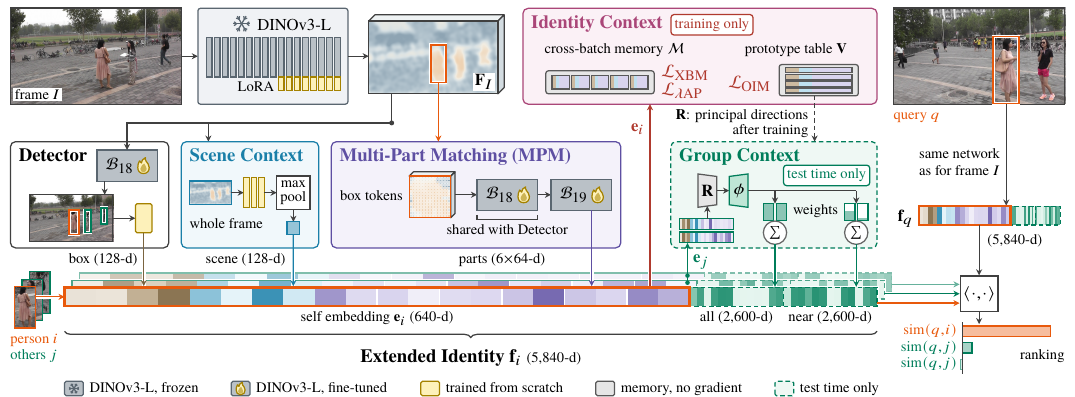}
\caption{\textbf{Overall architecture of \ourmodel{}.}
$\mathbf{F}_I$ (one principal component) and the embeddings are the model's outputs on two frames of PRW~\cite{PRW}; a stripe of $\mathbf{e}$ averages adjacent values, and a stripe of \emph{all} or \emph{near} shows its largest-magnitude value.
Segment widths follow the dimensions only within $\mathbf{e}$; detection scores are not drawn.
The bars behind $\mathbf{f}_i$ are the $\mathbf{f}_j$ of the other detected persons $j$ in $I$, computed likewise.
Details: \cref{fig:group,fig:mpm,fig:identity}.}
\label{fig:arch}
\end{figure*}

We present \ourmodel{} (\cref{fig:arch}), which extends the identity embedding with three modules and trains it with a fourth.
Its backbone is the first 17 blocks of DINOv3-L with frozen pre-trained weights; low-rank adaptation (LoRA)~\cite{LoRA} trains updates of the last eight.
Two modules take \emph{external} context from the frame: \emph{scene context} appends one vector per frame to the embedding of every person, and at test time \emph{group context} appends two descriptors of the other people, so that comparing two persons also compares their companions.
\emph{Multi-part matching} (MPM) passes the tokens of each person box through the next two DINOv3-L blocks, which it fine-tunes, and pools the output into part descriptors.
\emph{Identity context} is \emph{internal} to the model: it trains the identity embedding against the model's memory of training identities, a prototype table~\cite{OIM} and a cross-batch memory~\cite{XBM}.

On PRW, CUHK-SYSU, and \ourdataset{}, \ourmodel{} reaches 75.9, 98.5, and 61.4 mAP (\cref{sec:exp_sota}), against the strongest previous methods in our comparison: 62.0 and 97.8 for DiffPS~\cite{DiffPS}, and 47.3 for SEAS~\cite{SEAS}, which we retrain on \ourdataset{}.
\ourmodel{}\beforelora{}, the same model without LoRA, reaches 73.3, 98.3, and 59.9.
The four modules raise the PRW mAP of the base model from 56.28 to 73.33 (\ourmodel{}\beforelora{}), and removing any one of them from \ourmodel{} lowers the accuracy on at least one benchmark.
Their contributions differ across benchmarks: scene context helps mainly on \ourdataset{}, group context mainly on PRW, MPM on all three, and identity context mainly on PRW.

Our earlier paper~\cite{GLCNet} introduced \ourdataset{} and \ourmodelconf{}, a ResNet-50 network built on SeqNet~\cite{SeqNet}, and evaluated it on \ourdataset{} and in cross-dataset transfer; its results on CUHK-SYSU and PRW appear in the preprint~\cite{GLCNet_arXiv}.
We retain the dataset and redesign the method into its successor, \ourmodel{}: the backbone is a frozen foundation model adapted with LoRA; scene context keeps its encoder of convolutions and max pooling, now on the features of the frozen backbone; group context changes from an encoder trained within the embedding to a kernel without learnable parameters, applied at test time; MPM is new; and the online instance matching (OIM)~\cite{OIM} supervision of \ourmodelconf{} is extended into identity context with a cross-batch memory and two losses on it.
The supplementary material traces the development path from \ourmodelconf{} to \ourmodel{} on PRW, reports detection accuracy and cross-dataset transfer, and gives a survey of person search approaches.
We also discuss potential applications (\cref{sec:applications}) and limitations (\cref{sec:limitations}).

We revisit the person search framework on a frozen vision foundation model: we adopt simple designs where they raise accuracy, such as LoRA and a pre-trained transformer block as the first-stage region-of-interest (RoI) head, and remove inherited components that bring little or no gain (\cref{sec:overview}).
On this framework, our main contributions are:
\begin{itemize}
\item \textbf{Group context.} We extend the identity embedding with group context: descriptors of the co-occurring detections that are appended at test time and compared by a set kernel without learnable parameters.
\item \textbf{Multi-part matching.} We propose MPM, which runs the pre-trained blocks after the backbone, kept trainable, on the tokens of each person box and yields part descriptors of several granularities.
\item \textbf{Identity context.} We train the identity embedding against the prototype table of OIM and a cross-batch memory of GT boxes, the latter with a multi-positive loss and a $\lambda$-AP ranking loss on detected boxes.
\item \textbf{Experiments.} All experiments on \ourmodel{} are new, covering three benchmarks with ablations of every module; on \ourdataset{}~\cite{GLCNet}, our earlier large-scale person search dataset in the wild with about 160K frames and 3K identities, we also retrain published methods with their released code.
\end{itemize}

\section{Related Work}\label{sec:related}

\textbf{Person search.}
Two-step methods run a separate detector and re-ID model~\cite{PRW,IGPN,TCTS}, whereas one-step methods share one network, starting from OIM~\cite{OIM} on Faster \mbox{R-CNN}~\cite{FasterRCNN} and extended by mediating the conflict between the two tasks~\cite{NAE,FDPS} (with routed low-rank adapters in~\cite{FSLoRA}), by transformer designs~\cite{PSTR,COAT}, and by diffusion-based models~\cite{PSDiff,DiffPS}.
Human-centric pre-training supplies stronger backbones~\cite{SOLIDER,PLIP,PretrainPS}; general-purpose vision foundation models~\cite{DINOv2,DINOv3} have mostly guided pseudo labels or pre-training~\cite{SAMSICO,FMUPS,CLASP}, and DiffPS~\cite{DiffPS} takes a pre-trained diffusion network as its backbone.
\ourmodel{} builds on frozen DINOv3-L blocks~\cite{DINOv3} with plain LoRA shared by both tasks and no person-specific pre-training, and adds what person search needs: external context, adaptation of later blocks to person-level re-ID, and a cross-batch identity memory.
Part-based re-ID models such as MGN~\cite{mm_reid_1} pool horizontal stripes of the body at several granularities; MPM applies such stripes to pre-trained transformer blocks fine-tuned on the box tokens.

\textbf{Survey of approaches.}
We surveyed 93 prior approaches besides \ourmodelconf{}; the supplementary material lists them all.
Across the 93, three regularities stand out: of the 29 approaches found to use context, 7 carry it into the matched embedding and only 3 of these include group context; of the 76 whose matching granularity we determined, 8 match more than one spatial granularity of the box; and among the 70 whose backbone is recorded, DiffPS alone builds on a frozen general-purpose foundation model.

\textbf{Context in person search.}
Context aids object detection~\cite{RoleOfContext,SIN}, group re-ID~\cite{group_reID1,group_reID2}, and, through companions, person re-ID~\cite{GroupAssociation,SubjectCentricGroup}; person search methods use it in four ways.
Query-guided models condition the gallery representation on the query~\cite{NeuralPS,QEEPS,IGPN}, so the gallery is processed again for every query; re-scoring methods adjust a query--gallery score at test time, with context graphs~\cite{CTXG}, the CBGM of SeqNet~\cite{SeqNet}, the companion-based rankings of TDN~\cite{TDN} and MI$^3$C~\cite{MI3C}, or a filter of unlikely gallery frames~\cite{GFN}.
Training-time methods let context shape features or pseudo labels and drop it at inference~\cite{R_siam,CGPS}, and embedding methods inject it into the person feature~\cite{MI3C}, as \ourmodelconf{}~\cite{GLCNet} does with learned scene and group encoders, or use it to denoise that feature~\cite{SEAS}.
MI$^3$C concatenates scene, surrounding, instance, and part embeddings and, like \ourmodel{}, compares each only with its counterpart; a trained transformer brings the other instances of the frame into the instance embedding.
In \ourmodel{}, scene context is one vector per frame inside the embedding of each person, trained with it.
Group context is not trained: each detected person is described by the other detections in its frame, projected onto the principal subspace of the learned identity prototypes and aggregated by a polynomial set kernel.
Attached to each box, it needs no person correspondence across frames, unlike CBGM, the companion-based rankings, and~\cite{SubjectCentricGroup}; each gallery frame is processed once.

\textbf{Identity memory and ranking objectives.}
With few instances per identity and many unlabeled persons, one-step models usually supervise re-ID against a memory.
OIM~\cite{OIM} keeps a momentum-updated prototype table of labeled identities and a circular queue of unlabeled persons; its variants make the matching hierarchical with detection~\cite{HOIM}, replace the table with a queue of recent instance embeddings from a slowly updated copy of the network~\cite{DMRNet}, or normalize features with identity prototypes~\cite{OIMNet++}.
Outside person search, cross-batch memory~\cite{XBM} reuses the embeddings of recent mini-batches as a large pool of pairs, and ranking objectives optimize average precision through smooth or quantized surrogates~\cite{FastAP,SmoothAP} or weight pairwise terms by the change in the metric that swapping a pair would cause~\cite{LambdaRank}.
The identity context of \ourmodel{} keeps the prototype table of OIM and adds a cross-batch memory of GT boxes, and a multi-positive loss and a $\lambda$-AP ranking loss score each anchor against all of its positives.

\section{Method}
\label{sec:method}

\subsection{Overview}
\label{sec:overview}

\Cref{fig:arch} shows the architecture of \ourmodel{}.
A frame $I$ is encoded once by a frozen DINOv3-L backbone~\cite{DINOv3} adapted with LoRA; a region proposal network (RPN) and two sequential RoI stages detect the persons in it; and every person $i$ receives an embedding, its \emph{self embedding} $\mathbf{e}_i$, which is compared across frames,
\begin{equation}
\begin{aligned}[b]
\mathbf{x}_i &= \big[\, \mathbf{W}_b \mathbf{b}_i;\ \mathbf{W}_c \mathbf{c}_I;\ \mathbf{W}_1 \mathbf{p}_i^{1};\ \dots;\ \mathbf{W}_6 \mathbf{p}_i^{6} \,\big] \in \mathbb{R}^{640}, \\
\mathbf{e}_i &= \mathbf{x}_i \,/\, \lVert \mathbf{x}_i \rVert_2 .
\end{aligned}
\label{eq:embedding}
\end{equation}
Here $\mathbf{b}_i$ is the box feature, one appearance vector pooled over the box (\cref{sec:base}), $\mathbf{c}_I$ the scene vector shared by all boxes of $I$ (\cref{sec:scene}), and $\mathbf{p}_i^{1},\dots,\mathbf{p}_i^{6}$ the part vectors of MPM (\cref{sec:mpm}), all 1,024-dimensional.
Each $\mathbf{W}$ (written as a product for brevity) is a linear layer followed by batch normalization that outputs 128 dimensions for the box and the scene segment and 64 for each part.

As the segments are concatenated and not fused, the similarity of two self embeddings is a sum of like-with-like comparisons: with $\tilde{\mathbf{b}}_i = \mathbf{W}_b\mathbf{b}_i$, $\tilde{\mathbf{c}}_I = \mathbf{W}_c\mathbf{c}_I$, and $\tilde{\mathbf{p}}_i^{k} = \mathbf{W}_k\mathbf{p}_i^{k}$, a query $q$ in frame $I_q$ and a candidate $g$ in frame $I_g$ give
\begin{equation}
\mathbf{e}_q^{\top}\mathbf{e}_g = \frac{\tilde{\mathbf{b}}_q^{\top}\tilde{\mathbf{b}}_g +\tilde{\mathbf{c}}_{I_q}^{\top}\tilde{\mathbf{c}}_{I_g} + \sum_{k=1}^{6}\tilde{\mathbf{p}}_q^{k\top}\tilde{\mathbf{p}}_g^{k}}{\lVert\mathbf{x}_q\rVert_2\,\lVert\mathbf{x}_g\rVert_2},
\label{eq:decomposition}
\end{equation}
in which a part is compared exclusively with the same part, and a scene with a scene; within the self embedding, the weight of each term is learned through its projection.

Within the frame, scene context (\cref{sec:scene}) adds a segment of $\mathbf{e}_i$ shared by the persons of a frame; group context (\cref{sec:group}) appends to $\mathbf{e}_i$, at test time only, two descriptors of the other detected persons, without learnable parameters or training loss; and MPM (\cref{sec:mpm}) adds six part segments.
Beyond the frame, identity context (\cref{sec:identity}) supervises $\mathbf{e}_i$ during training with three losses on non-parametric memories of the training identities; one of these memories, the prototype table $\mathbf{V}$, is kept after training and gives group context the subspace in which it compares persons.
\Cref{tab:vs_conference} contrasts each component with its counterpart in \ourmodelconf{}~\cite{GLCNet}; inherited components that brought little or no gain in our tests on the new backbone are removed, among them the second-stage classifier of SeqNet~\cite{SeqNet} (\cref{sec:base}) and the unlabeled queue of OIM (\cref{sec:identity}).

\subsection{Detection Framework on a Frozen Foundation~Model}
\label{sec:base}

The detector follows the two-stage paradigm of Faster \mbox{R-CNN}~\cite{FasterRCNN} with the sequential refinement of SeqNet~\cite{SeqNet}, rebuilt around a frozen vision transformer.

\textbf{Backbone.}
We use DINOv3-L~\cite{DINOv3}, a vision transformer with 24 blocks and a patch size of 16, and keep its first 17 blocks (the cut lies after block 17).
The other DINOv3 sizes (\cref{sec:exp_addons}) keep their first 8~of~12 blocks (S, S+, and~B), 22~of~32 (H+), and 28~of~40 (7B).
The output of the 17th block, reshaped to a map $\mathbf{F}_I$ of stride 16 with 1,024 channels, is the single feature read by the rest of the network; no feature pyramid is built, and all pre-trained backbone weights are frozen.
The last eight retained blocks are adapted with LoRA~\cite{LoRA}: every linear layer of their attention and MLP uses the weight $\mathbf{W}^{\text{pre}} + \mathbf{B}\mathbf{A}$, where the pre-trained $\mathbf{W}^{\text{pre}}$ stays frozen and $\mathbf{B}\mathbf{A}$ is a trainable update of rank 16 ($\sim$2.1~M parameters in total); the model without this adaptation is denoted \ourmodel{}\beforelora{}.
The backbone encodes training frames one by one, as at test time, since zero-padding a mini-batch changes the positional encoding of the padded frames.

\textbf{Choice of backbone.}
Unlike \ourmodelconf{}, \ourmodel{} has no ResNet-50 variant, since several of its components rely on a pre-trained vision transformer.
\begin{table}[!t]
\renewcommand{\arraystretch}{1.35}%
\setlength\tabcolsep{1.5mm}
\scriptsize
\centering
\caption{\textbf{\ourmodel{} versus its predecessor \ourmodelconf{}~\cite{GLCNet}, component~by~component}}
\label{tab:vs_conference}
\begin{tabularx}{\columnwidth}{@{}>{\raggedright\arraybackslash}p{1.6cm}>{\raggedright\arraybackslash}p{3.08cm}>{\raggedright\arraybackslash}X@{}}
\toprule
Component & \ourmodelconf{} & \ourmodel{} \\
\midrule
Backbone & ResNet-50, end-to-end & DINOv3-L, frozen, LoRA \\
\arrayrulecolor{black!25}\specialrule{0.3pt}{0.6pt}{0.6pt}\arrayrulecolor{black}
Detection & SeqNet~\cite{SeqNet} & DINOv3-block first-stage head \\
\arrayrulecolor{black!25}\specialrule{0.3pt}{0.6pt}{0.6pt}\arrayrulecolor{black}
Scene context & convolutional encoder & kept \\
\arrayrulecolor{black!25}\specialrule{0.3pt}{0.6pt}{0.6pt}\arrayrulecolor{black}
Group context & learned encoder & test-time set kernel \\
\arrayrulecolor{black!25}\specialrule{0.3pt}{0.6pt}{0.6pt}\arrayrulecolor{black}
Part features & -- & MPM \\
\arrayrulecolor{black!25}\specialrule{0.3pt}{0.6pt}{0.6pt}\arrayrulecolor{black}
Embedding & NAE~\cite{NAE}, attention~\cite{SEAttention} & projection, $\ell_2$ normalization \\
\arrayrulecolor{black!25}\specialrule{0.3pt}{0.6pt}{0.6pt}\arrayrulecolor{black}
Re-ID loss & OIM~\cite{OIM} & OIM, cross-batch memory, $\lambda$-AP \\
\bottomrule
\end{tabularx}
\end{table}
The first-stage head below and MPM (\cref{sec:mpm}) run the pre-trained blocks that follow the cut, on the tokens of each box, with the class and register tokens~\cite{ViTRegisters} of the pre-trained model and the rotary positional encoding~\cite{RoFormer} recomputed on the box (MPM takes the box tokens directly from the patch tokens of the backbone).
LoRA adapts the linear layers of frozen transformer blocks, whereas \ourmodelconf{} trains its ResNet-50 end-to-end.
The continued blocks play a role similar to that of the last ResNet-50 stage in the RoI heads of SeqNet~\cite{SeqNet} and \ourmodelconf{} or of the pre-trained decoder in the detector head of imTED~\cite{imTED}, and most of the gain of MPM comes from them: on the base, pooling the box tokens into parts without the blocks barely changes the PRW mAP, and widening the embedding to the width it has with MPM recovers a small fraction of the gain (\cref{sec:exp_mpm}).
Scene, group, and identity context do not depend on the type of backbone, and the backbone alone does not explain the accuracy: on the same frozen backbone, the four modules raise the PRW mAP of the base from 56.28 to 73.33 (\ourmodel{}\beforelora{}, \cref{sec:exp_modules}); \ourmodelconf{} with the first 18 blocks of DINOv3-L as its frozen backbone and a part head reaches 57.34 in a separate set of runs, not a controlled comparison (see the supplementary material).

\textbf{Proposals and first stage.}
\begin{figure*}[!t]
\centering
\includegraphics[width=\linewidth]{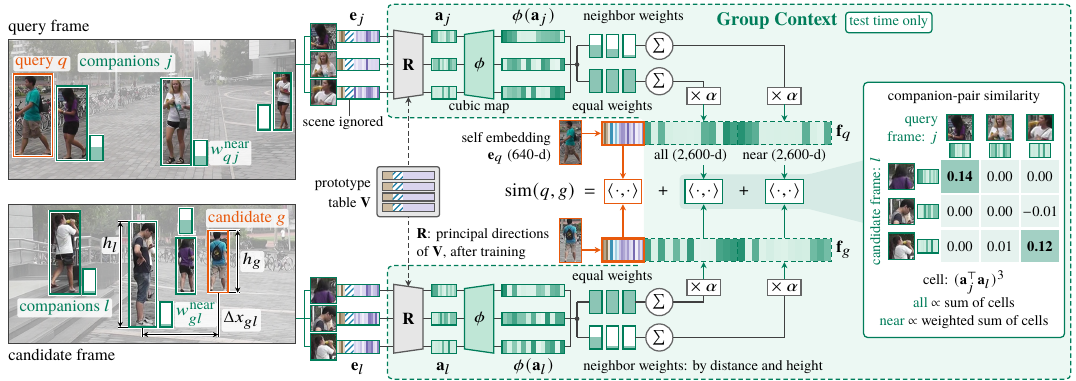}
\caption{\textbf{Group context and the test-time similarity.}
Here $q$ and $g$ are the same person; self embeddings $\mathbf{e}$ and stripe colors as in \cref{fig:arch}; gauges: companion weights (full gauge: weight 1; detection scores and normalization not drawn).
The neighbor weight falls with horizontal distance and height difference.
Companion-pair similarity: a companion present in both frames gives a large cell.
$\alpha$: a constant.
Boxes (except the GT box of $q$), weights, stripes, and cells come from the model on two training frames of PRW~\cite{PRW}.}
\label{fig:group}
\end{figure*}
A region proposal network~\cite{FasterRCNN} on $\mathbf{F}_I$ produces the proposals.
For each proposal, RoIAlign~\cite{MaskRCNN} extracts a $14\times14$ grid of tokens, which is prefixed with the learned class and register token embeddings of the pre-trained model and passed through the 18th DINOv3 block, \ie, the pre-trained block that follows the cut.
The block and the prefix tokens are fine-tuned, and the rotary positional encoding is recomputed on the grid of the RoI.
The output patch tokens are max-pooled, batch-normalized, and fed to a box regressor and a person/background classifier, whose person probability is the detection score $s_i$.

\textbf{Second stage.}
The boxes regressed by the first stage are pooled again from $\mathbf{F}_I$, with no gradient flowing through them.
A light head, a $1\times1$ convolution of stride 2 with batch normalization and ReLU followed by global max pooling, turns each RoI into the box feature $\mathbf{b}_i$ of \cref{eq:embedding} and feeds a second box regressor.
The second stage has no classifier: the detection score remains $s_i$, and, unlike in norm-aware embeddings~\cite{NAE}, the embedding norm carries no detection semantics.
All re-ID features of a person are computed on the first-stage box; the second regression gives the final box, which is reported, deduplicated, and used for the geometry of group context (\cref{sec:group}).

During training, the second-stage boxes are sampled from the first-stage outputs together with the GT boxes, and a box is positive if its IoU with a GT box is at least 0.5.
As background boxes carry no loss in the second stage, only positive boxes are passed through it.

\subsection{Scene Context}
\label{sec:scene}

Scene context extends the embedding of every person in a frame with one descriptor of the whole frame: a point-wise extractor $\psi$, three $1\times1$ convolutions with batch normalization and ReLU ($1{,}024\to256\to256\to1{,}024$ channels), is applied to $\mathbf{F}_I$ and max-pooled over all positions,
\begin{equation}
\mathbf{c}_I = \max_{u,v}\ \psi(\mathbf{F}_I)[u,v] \in \mathbb{R}^{1{,}024}.
\label{eq:scene}
\end{equation}
Scene context reads only $\mathbf{F}_I$, uses neither scene nor camera labels, and is trained solely by the identity losses of \cref{sec:identity}, through $\mathbf{e}_i$.
At test time it acts through the scene term of \cref{eq:decomposition}, which compares the frame of the query with the frame of the candidate; the numerator of this term is the same for all boxes of a gallery frame.

\subsection{Group Context}
\label{sec:group}

Within the same frame, the companions of a person, \ie, the other persons detected in it, form an unordered, unlabeled set of varying size.
Group context describes this set for every detected person and compares two such sets with a kernel (\cref{fig:group}); it needs nothing but the prototype table $\mathbf{V}$ of identity context (\cref{sec:identity}), left by training, and the detections of the frame.

\textbf{Identity subspace.}
Companions are compared in the subspace in which the training identities differ most: in the prototype table of the trained model, the columns of the scene segment are set to zero, the mean row is removed, and the top 24 right singular vectors form the rows of $\mathbf{R}\in\mathbb{R}^{24\times640}$.
A detected person $j$ is then represented by
\begin{equation}
\mathbf{a}_j = \mathbf{R}\,(\mathbf{e}_j - \boldsymbol{\mu}) \in \mathbb{R}^{24},
\label{eq:project}
\end{equation}
where $\boldsymbol{\mu}$ is the mean prototype, so that $\mathbf{a}_j$ describes how person $j$ deviates from the average identity.
As $\mathbf{R}$ vanishes on the scene columns, group context leaves the comparison of scene segments to the scene term of \cref{eq:decomposition}.

\textbf{A kernel between sets of companions.}
Let $\phi:\mathbb{R}^{24}\to\mathbb{R}^{2{,}600}$ be the explicit feature map of the cubic kernel, $\langle\phi(\mathbf{a}),\phi(\mathbf{a}')\rangle=(\mathbf{a}^{\top}\mathbf{a}')^{3}$, with one coordinate per monomial of degree three ($\binom{26}{3}=2{,}600$), and let $\mathcal{C}_i$ be the companions of person $i$, \ie, the other final detections of the frame whose IoU with $i$ is below 0.5; all box geometry in this section refers to the final boxes.
Person $i$ receives two companion descriptors, its \emph{all} and \emph{near} segments, indexed by $\nu\in\{\text{all},\text{near}\}$,
\begin{equation}
\mathbf{z}_i^{\nu} = \frac{\tilde{\mathbf{z}}_i^{\nu}}{\lVert\tilde{\mathbf{z}}_i^{\nu}\rVert_2}, \qquad
\tilde{\mathbf{z}}_i^{\nu} = \sum_{j\in\mathcal{C}_i} w_{ij}^{\nu}\, s_j\, \phi(\mathbf{a}_j),
\label{eq:descriptor}
\end{equation}
and $\mathbf{z}_i^{\nu}=\mathbf{0}$ if the person has no companion; each companion is weighted by its detection score $s_j$.
The segment $\nu{=}\text{all}$ uses $w_{ij}^{\text{all}}{=}1$, and the segment $\nu{=}\text{near}$ favors companions beside the person at a similar scale through decaying neighbor weights,
\begin{equation}
w_{ij}^{\text{near}} = 2^{-\Delta x_{ij}/(\tau_x h_i)}\cdot 2^{-|\ln(h_j/h_i)|/\tau_h},
\label{eq:near}
\end{equation}
where $\Delta x_{ij}=|\bar{x}_j-\bar{x}_i|$ is the absolute horizontal distance between the two box centers, $\bar{x}$ and $h$ are the center abscissa and the height of a box, and $\tau_x{=}1.5$ and $\tau_h{=}0.2$ are empirical constants; the supplementary material gives the sensitivity to them, to the rank, and to the degree of the kernel.

The inner product of two such descriptors is a normalized kernel between the two companion sets,
\begin{equation}
\mathbf{z}_q^{\nu\top}\mathbf{z}_g^{\nu} = \frac{K^{\nu}(\mathcal{C}_q,\mathcal{C}_g)}{\sqrt{K^{\nu}(\mathcal{C}_q,\mathcal{C}_q)\,K^{\nu}(\mathcal{C}_g,\mathcal{C}_g)}},
\label{eq:setkernel}
\end{equation}
\begin{equation}
K^{\nu}(\mathcal{C}_q,\mathcal{C}_g) = \sum_{j\in\mathcal{C}_q}\sum_{l\in\mathcal{C}_g} w_{qj}^{\nu}s_j\, w_{gl}^{\nu}s_l\, \big(\mathbf{a}_j^{\top}\mathbf{a}_l\big)^{3}.
\label{eq:kernel}
\end{equation}
The cube lets the pairs that agree strongly in the identity subspace dominate the sum over the many weakly similar pairs, and $K^{\nu}$ can be read as a soft count of the companions common to the two frames, normalized to a cosine in \cref{eq:setkernel}; with $\phi$, this comparison of two sets reduces to one inner product.
Earlier match kernels compare the local descriptors of two images through an explicit feature map~\cite{EMK} or a power of the similarity, typically the cube~\cite{SMK}; group context uses both, for the companions of two persons.

\textbf{Extended identity.}
At test time, the \emph{extended identity} of a person is
\begin{equation}
\mathbf{f}_i = \big[\,\mathbf{e}_i;\ \alpha\,\mathbf{z}_i^{\text{all}};\ \alpha\,\mathbf{z}_i^{\text{near}}\,\big],
\label{eq:testdescriptor}
\end{equation}
where the scale $\alpha{=}0.4$, an empirical constant, gives each companion segment 40\% of the norm of the self embedding.
The self term of \cref{eq:segments} thus remains the main evidence: with all three inner products at their maximum, the two group terms make up about a quarter of the similarity, and they would weigh as much as the self term only at $\alpha{=}1/\sqrt{2}$ (\cref{sec:exp_group} varies $\alpha$).
The frame of the query is passed through the detector like a gallery frame; the self embedding $\mathbf{e}_q$ is computed on the GT query box, and its companions are the \emph{detections} of the query frame, never GT boxes.

\textbf{Similarity.}
Following confidence-weighted similarity~\cite{PRW}, the whole extended identity $\mathbf{f}_g$ of a gallery detection $g$ is multiplied by its detection score $s_g$, after the concatenation; that of the query is not.
The inner product of the two extended identities then splits into three \mbox{segment-wise}~terms,
\begin{equation}
\begin{aligned}[b]
d_0 &= s_g\,\mathbf{e}_q^{\top}\mathbf{e}_g, \\
d_1 &= \alpha^2 s_g\,\mathbf{z}_q^{\text{all}\top}\mathbf{z}_g^{\text{all}}, \quad
d_2 = \alpha^2 s_g\,\mathbf{z}_q^{\text{near}\top}\mathbf{z}_g^{\text{near}},
\end{aligned}
\label{eq:segments}
\end{equation}
and the final similarity is their sum,
\begin{equation}
\mathrm{sim}(q,g) = d_0 + d_1 + d_2 ,
\label{eq:similarity}
\end{equation}
\ie, the inner product $s_g\,\mathbf{f}_q^{\top}\mathbf{f}_g$: the group terms are added to the self term with no weight other than $\alpha^2$.

\subsection{Multi-Part Matching}
\label{sec:mpm}

\begin{figure}[!t]
\centering
\includegraphics[width=\linewidth]{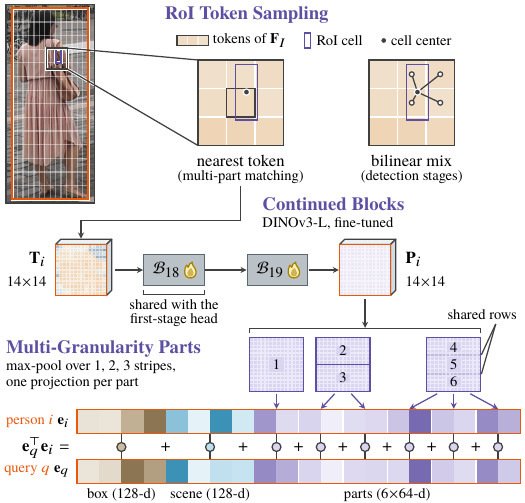}
\caption{\textbf{Multi-part matching (MPM).}
$\mathcal{B}_{18}$, $\mathcal{B}_{19}$: DINOv3 blocks 18, 19.
Person $i$, query $q$, token colors, stripe colors, and the box and scene segments as in \cref{fig:arch} (frames from PRW~\cite{PRW}).}
\label{fig:mpm}
\end{figure}

Scene and group context read the frame around a person; MPM reads the detail inside its box.
The head that computes the box feature $\mathbf{b}_i$ is a single layer trained from scratch on the backbone tokens, and $\mathbf{b}_i$ is one pooled vector, which discards where on the body a cue was observed.
MPM instead uses the pre-trained blocks beyond the cut at the level of the person box: it continues the transformer on the tokens of each RoI, the source of most of its gain (\cref{sec:exp_mpm}), and reads the result part by part (\cref{fig:mpm}).

\textbf{RoI token sampling.}
MPM lays a $14\times14$ grid over the box and, for each cell, takes the backbone token that lies under the cell center instead of the bilinear mixture of neighbors that RoIAlign gives the two detection stages,
\begin{equation}
\mathbf{T}_i[u,v] = \mathbf{F}_I\big[\lfloor \hat{y}_u/16 \rfloor,\ \lfloor \hat{x}_v/16 \rfloor\big], \quad u,v\in\{1,\dots,14\},
\label{eq:token}
\end{equation}
where $(\hat{x}_v,\hat{y}_u)$ is the center of cell $(u,v)$ in pixel coordinates of the frame, 16 is the stride of $\mathbf{F}_I$, and $\mathbf{F}_I$ is indexed from~zero.

\textbf{Continued blocks.}
The 196 tokens, prefixed with MPM's own class and register tokens $\mathbf{t}$, pass through the two pre-trained blocks that follow the cut,
\begin{equation}
\mathbf{P}_i = \mathcal{B}_{19}\big(\mathcal{B}_{18}\big([\,\mathbf{t};\ \mathbf{T}_i\,]\big)\big),
\label{eq:blocks}
\end{equation}
where $\mathcal{B}_{18}$ and $\mathcal{B}_{19}$ are the 18th and 19th DINOv3 blocks and $\mathbf{P}_i$ keeps the $14\times14$ patch tokens of the output.
Both blocks are fine-tuned, with the rotary positional encoding recomputed on the grid of the RoI, \ie, relative to the person.
Block $\mathcal{B}_{18}$ is shared with the first-stage head (\cref{sec:base}): it is trained by the detection and the re-ID losses together, and sharing it saves the parameters of one block.

\textbf{Multi-granularity parts.}
The output $\mathbf{P}_i$ is max-pooled over horizontal stripes at three granularities, as in multi-granularity part models for re-ID~\cite{mm_reid_1}: the whole grid, its upper and lower halves, and its upper, middle, and lower thirds (adjacent thirds share one row of the grid),
\begin{equation}
\mathbf{p}_i^{k} = \max_{(u,v)\in\mathcal{S}_k} \mathbf{P}_i[u,v], \qquad k = 1,\dots,6,
\label{eq:parts}
\end{equation}
where $\mathcal{S}_1,\dots,\mathcal{S}_6$ denote the six stripes; by \cref{eq:decomposition}, each part of the query is matched against the same part of the candidate.
MPM is best understood as an adaptation of the later blocks of the foundation model to person-level re-ID.

\subsection{Identity Context}
\label{sec:identity}

\begin{figure}[!t]
\centering
\includegraphics[width=\linewidth]{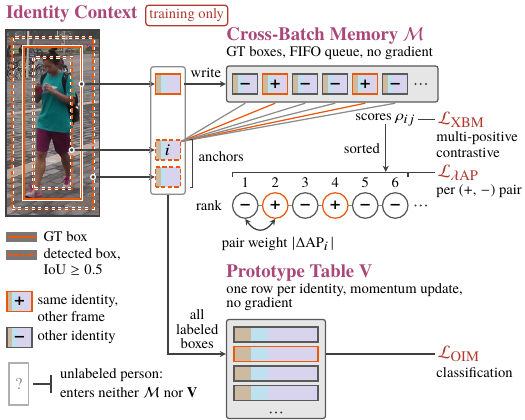}
\caption{\textbf{Identity context (training only).}
Bars: self embeddings $\mathbf{e}$ (box, scene, parts) as in \cref{fig:arch}; orange outline: the identity of the person shown; scores and ranking are drawn for anchor~$i$.
Frame from PRW~\cite{PRW}, detected boxes drawn for illustration.}
\label{fig:identity}
\end{figure}

Unlike the three modules above, identity context adds no segment to the extended identity of a person; its losses act during training only.
A training step sees a few frames, which hold far fewer identities than the training set; as in OIM~\cite{OIM}, we therefore supervise $\mathbf{e}_i$ against memories that persist across steps.
Identity context consists of two non-parametric memories, which the model writes with its own embeddings and which receive no gradient, and three losses that read them (\cref{fig:identity}).

\textbf{Identity prototypes.}
The first memory is the prototype table of OIM, $\mathbf{V}=[\mathbf{v}_1,\dots,\mathbf{v}_L]^{\top}$, with unit-norm prototypes, one per training identity, against which every \mbox{labeled} second-stage box $i$, with identity $y_i$, is classified,
\begin{equation}
\mathcal{L}_{\text{OIM}} = -\frac{1}{|\mathcal{I}|}\sum_{i\in\mathcal{I}} \log \frac{\exp\big(\kappa\,\mathbf{e}_i^{\top}\mathbf{v}_{y_i}\big)}{\sum_{y=1}^{L}\exp\big(\kappa\,\mathbf{e}_i^{\top}\mathbf{v}_{y}\big)},
\label{eq:oim}
\end{equation}
where $\mathcal{I}$ is the set of labeled boxes of the step and $\kappa{=}20$ is the logit scale shared by all re-ID losses.
The prototype is then moved toward the embedding, $\mathbf{v}_{y_i}\leftarrow\mathrm{norm}\big(\eta\,\mathbf{v}_{y_i}+{(1-\eta)\,\mathbf{e}_i}\big)$, with momentum $\eta{=}0.5$ and $\mathrm{norm}(\cdot)$ the $\ell_2$ normalization.
We do not keep OIM's unlabeled queue: unlabeled persons enter the detection losses only.

\textbf{Cross-batch memory.}
The second memory is a cross-batch memory (XBM)~\cite{XBM} of individual instances: a first-in-first-out queue $\mathcal{M}$ of 4,096 entries $(\mathbf{m}_j, y_j, I_j)$, each an embedding with its identity and frame.
The memory receives one entry per labeled person and frame: the embedding of the \emph{GT} box of the person, whenever this box is among the sampled second-stage boxes (\cref{sec:base}).
The anchors $\mathcal{A}$ scored against the memory are the remaining labeled second-stage boxes, \ie, boxes \emph{predicted} by the first stage that overlap a labeled person with an IoU of at least 0.5.

For an anchor $i$, the positives and negatives in the memory are
\begin{equation}
\mathcal{P}_i = \{\,j : y_j = y_i,\ I_j \neq I_i\,\}, \qquad \mathcal{N}_i = \{\,j : y_j \neq y_i\,\}.
\label{eq:posneg}
\end{equation}
With $\rho_{ij}=\mathbf{e}_i^{\top}\mathbf{m}_j$ computed against the memory as it stands before the current step is enqueued, the first memory loss is a multi-positive contrastive loss~\cite{SupCon},
\begin{equation}
\mathcal{L}_{\text{XBM}} = -\frac{1}{|\mathcal{A}^{+}|}\sum_{i\in\mathcal{A}^{+}} \frac{1}{|\mathcal{P}_i|}\sum_{p\in\mathcal{P}_i} \log \frac{\exp(\kappa\,\rho_{ip})}{\sum\limits_{j\in\mathcal{P}_i\cup\mathcal{N}_i}\exp(\kappa\,\rho_{ij})},
\label{eq:xbm}
\end{equation}
where $\mathcal{A}^{+}\subseteq\mathcal{A}$ holds the anchors with at least one positive.

\textbf{$\lambda$-AP ranking loss.}
Person search is evaluated by the average precision (AP) of a ranked gallery, whereas $\mathcal{L}_{\text{OIM}}$ and $\mathcal{L}_{\text{XBM}}$ are classification-type losses; the memory, whose entries carry identities and frames, is itself a small gallery on which the ranking of an anchor can be optimized directly.
Let $r_i(j)$ be the rank of entry $j$ when $\mathcal{P}_i\cup\mathcal{N}_i$ is sorted by decreasing $\rho_{ij}$, so that $\mathrm{AP}_i = \frac{1}{|\mathcal{P}_i|}\sum_{p\in\mathcal{P}_i} \pi_i(p)/r_i(p)$, with $\pi_i(j)$ the number of positives ranked at or above entry $j$.
In the spirit of LambdaRank~\cite{LambdaRank}, every positive--negative pair receives a logistic loss weighted by a change in AP,
\begin{equation}
\mathcal{L}_{\lambda\text{AP}} = \frac{1}{|\mathcal{A}^{+}|}\sum_{i\in\mathcal{A}^{+}} \sum_{\substack{p\in\mathcal{P}_i\\ n\in\mathcal{N}_i}} \lambda_{i,pn}\,\log\big(1+\exp(\kappa(\rho_{in}-\rho_{ip}))\big).
\label{eq:lambdaap}
\end{equation}
The weight depends on the member $j^{\ast}\in\{p,n\}$ of the pair that is currently ranked higher and on its rank $r^{\ast}=r_i(j^{\ast})$,
\begin{equation}
\lambda_{i,pn} = \frac{c^{\ast}}{|\mathcal{P}_i|\, r^{\ast}\,(r^{\ast}+1)}, \quad
c^{\ast} = \begin{cases} \pi_i(p), & j^{\ast} = p,\\ \pi_i(n)+1, & j^{\ast} = n.\end{cases}
\label{eq:lambda}
\end{equation}
This is exactly $|\Delta\mathrm{AP}_i|$ when $j^{\ast}$ is swapped with an entry of the other kind directly below it, and a lower bound on $|\Delta\mathrm{AP}_i|$ when $p$ and $n$ are swapped.
The weights are computed from the hard ranking and treated as constants, with no relaxation of the rank, and correctly ordered pairs keep a non-zero weight.
Both memory losses start after the first epoch, during which the memory is filled.

\subsection{Training Objective and Inference}
\label{sec:inference}

\textbf{Training.}
All trainable parts, \ie, the low-rank updates of the backbone, the proposal network, the two RoI heads, the scene extractor, the two fine-tuned DINOv3 blocks with their prefix tokens, and the projections of \cref{eq:embedding}, are optimized jointly with
\begin{equation}
\begin{aligned}[b]
\mathcal{L} ={}& \mathcal{L}_{\text{RPN}}^{\text{cls}} + \mathcal{L}_{\text{RPN}}^{\text{reg}} + \mathcal{L}_{1}^{\text{cls}} + 10\,\mathcal{L}_{1}^{\text{reg}} + \mathcal{L}_{2}^{\text{reg}} \\
&+ \mathcal{L}_{\text{OIM}} + \mathbf{1}_{[\text{epoch}\,\geq\,2]}\,\big(\mathcal{L}_{\text{XBM}} + \mathcal{L}_{\lambda\text{AP}}\big).
\end{aligned}
\label{eq:total}
\end{equation}
The first line holds the detection losses of the proposal network and of the two stages~\cite{FasterRCNN}; the second line is identity context, which also trains scene context and MPM.

\textbf{Inference.}
Each gallery frame is passed through the network once, and $s_i\mathbf{f}_i$ is stored for every final detection.
The query frame is processed in the same way, with the GT query box as an additional box, and the gallery detections are ranked by $\mathrm{sim}(q,g)$ of \cref{eq:similarity}.
Besides the weights, inference uses only the prototype table $\mathbf{V}$, from which $\mathbf{R}$ and $\boldsymbol{\mu}$ are derived; XBM is not used.
Group context costs one projection and one evaluation of $\phi$ per detection, plus detection on the query frame, and the stored extended identities grow from 640 to $640+2\times2{,}600=5{,}840$ dimensions.

\section{Dataset}\label{sec:dataset}

PRW~\cite{PRW} records one campus with six cameras and CUHK-SYSU~\cite{OIM} consists mostly of street snapshots, so a query is typically a walking or standing pedestrian in unchanged clothing; CUHK-SYSU averages fewer than three labeled boxes per identity and PRW has fewer than one thousand identities.
\ourdataset{}, which we introduced in our earlier paper~\cite{GLCNet}, draws on movies to lift these limits.
We summarize it here; the statistics of all three benchmarks are counted from the released annotation files and supersede those reported in~\cite{GLCNet} where they~differ.

\textbf{Construction.}
\ourdataset{} is built on the keyframes, person boxes, and cast labels of MovieNet~\cite{MovieNet}.
Every cast member is one identity across all movies, persons without a cast label remain as unlabeled boxes, and every frame comes from a different shot.
The identities are split into 2,083 training and 1,000 test identities with no overlap.
Because the full training set is large, training splits that keep at most $N \in \{10, 30, 70\}$ labeled boxes per identity were defined with the dataset~\cite{GLCNet}; the released annotation files contain splits for $N \in \{10, 30, 50, 70, 100\}$ (\cref{tab:dataset}).
\ourdataset{} is released at \url{https://huggingface.co/datasets/ZhengPeng7/MovieNet-PS} for non-commercial research and educational use under CC BY-NC-SA 4.0.

\textbf{Statistics.}
\begin{table}[!t]
\setlength\tabcolsep{1.5mm}
\scriptsize
\centering
\caption{\textbf{Statistics of \ourdataset{}, CUHK-SYSU, and PRW.} Labeled: boxes with identity. Lower block: \ourdataset{} training splits ($N$: maximum labeled boxes per identity; shaded: adopted) and test set (gallery 2,000). \ourdataset{} row: $N{=}100$ and Test (1,153 shared frames)}
\label{tab:dataset}
\begin{tabularx}{\columnwidth}{@{}>{\columncolor{white}[0pt][\tabcolsep]}l*{3}{>{\raggedleft\arraybackslash}X}>{\columncolor{white}[\tabcolsep][0pt]\raggedleft\arraybackslash}X@{}}
\toprule
Dataset & Frames & IDs & Boxes & Labeled \\
\midrule
CUHK-SYSU~\cite{OIM} & 18,184 & 8,432 & 96,143 & 23,430 \\
PRW~\cite{PRW} & 11,816 & 933 & 43,110 & 34,034 \\
\ourdataset{} & 159,796 & 3,083 & 258,417 & 176,511 \\
\midrule
\rowcolor{mygray}
Train, $N{=}10$ & 18,714 & 2,078 & 29,229 & 20,158 \\
Train, $N{=}30$ & 48,974 & 2,081 & 75,885 & 54,047 \\
Train, $N{=}50$ & 72,458 & 2,081 & 112,160 & 81,176 \\
Train, $N{=}70$ & 92,043 & 2,081 & 142,687 & 104,081 \\
Train, $N{=}100$ & 116,429 & 2,083 & 180,412 & 132,537 \\
Test & 44,520 & 1,000 & 81,023 & 43,974 \\
\bottomrule
\end{tabularx}
\end{table}
The union of the largest split and the test set covers 159,796 frames from 573 movies, 258,417 person boxes, and 3,083 identities; the two share 1,153 frames, while their identities are disjoint.
\begin{figure}[!t]
\centering
\includegraphics[width=\linewidth]{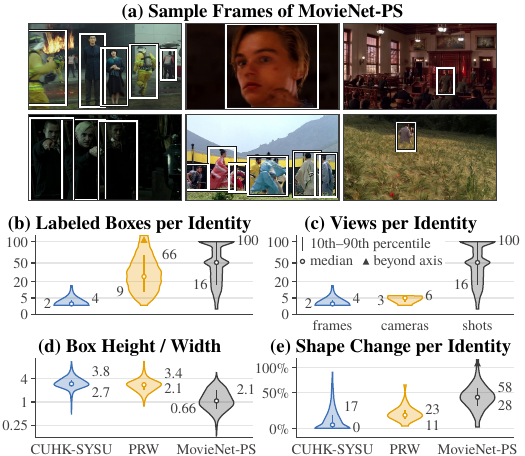}
\caption{\textbf{\ourdataset{} at a glance.} (a)~All GT boxes are shown. \mbox{(b)--(e)}~Over the data of \cref{tab:dataset}; an identity almost always has one box per frame (CUHK-SYSU) or shot (\ourdataset{}, at most 100 boxes); line-end numbers: 10th and 90th percentiles; $\blacktriangle$: up to 884 in (b), 219\% in (e); (b),~(c)~square-root, (d)~log, (e)~log(1\,+\,change) axes. (e)~Median relative height/width change between two boxes of an identity.}
\label{fig:dataset}
\end{figure}
Beyond scale, \ourdataset{} differs from the existing benchmarks in two ways.
Each identity carries 57.3 labeled boxes on average, against 2.8 on CUHK-SYSU and 36.5 on PRW (\cref{tab:dataset}; \cref{fig:dataset}(b)), almost all taken from different shots and, for one in six training identities, from different movies.
Its identities also appear in more varied scenes and box shapes: the middle 80\% of them appear in 16--100 shots, against 3--6 of the six fixed cameras on PRW and 2--4 frames on CUHK-SYSU (\cref{fig:dataset}(c)). The middle 80\% of its boxes have a height/width of 0.66--2.1 (\cref{fig:dataset}(d)), and the middle 80\% of its identities a shape change of 28--58\% (\cref{fig:dataset}(e)).

\textbf{Protocol.}
\begin{table*}[!t]
\setlength\tabcolsep{0.5mm}
\centering
\caption{\textbf{Comparison with state-of-the-art methods on CUHK-SYSU, PRW, and \ourdataset{} ($N{=}10$ training split, gallery size~2,000).} mAP and top-1 (\%); \ourmodel{} and \ourmodel{}\beforelora{}: mean$_{\pm\text{std}}$. $^{\P}$: extra training data beyond the general-purpose pre-training of the backbone. $^{*}$: pre-trained backbone weights frozen. \beforelora{}: without LoRA (\cref{sec:base}). $^{\dagger}$: with CBGM~\cite{SeqNet} on CUHK-SYSU and PRW; $^{\ddagger}$: with other added test-time re-scoring; OIM on PRW: from~\cite{NeuralPS}; \ourdataset{} results of OIM, NAE, NAE+, SeqNet, and \ourmodelconf{}: from~\cite{GLCNet}; others: retrained by us (\cref{sec:exp_sota}); --: not reported. Best in \textbf{bold}, best previous method \underline{underlined}; linked names have released code; unlinked: no released code, or the core of the method missing from it; superscript: venue and year}
\label{tab:sota}
\begin{minipage}{\textwidth}%
\scriptsize
{\hypersetup{urlcolor=cvprblue}%
\begin{minipage}[t]{0.493\textwidth}\vspace{0pt}
\begin{tabular*}{\linewidth}[t]{@{}c@{\hspace{0.5mm}}l@{\extracolsep{\fill}\hspace{0.9mm}}lcccccc@{}}
\toprule
 & & & \multicolumn{2}{c}{\makebox[0pt]{CUHK-SYSU}} & \multicolumn{2}{c}{\makebox[0pt]{PRW}} & \multicolumn{2}{r@{}}{\makebox[0pt][r]{\ourdataset{}}} \\
\cmidrule(lr){4-5} \cmidrule(lr){6-7} \cmidrule(l){8-9}
 & Method & Backbone & mAP & top-1 & mAP & top-1 & mAP & top-1 \\
\midrule
 & DPM+IDE~\cite{PRW}\raisebox{1.6pt}{\tiny CVPR'17} & AlexNet & -- & -- & 20.5 & 48.3 & -- & -- \\
 & CNN+CLSA~\cite{CLSA}\raisebox{1.6pt}{\tiny ECCV'18} & ResNet-50 & 87.2 & 88.5 & 38.7 & 65.0 & -- & -- \\
 & FPN+RDLR~\cite{RDLR}\raisebox{1.6pt}{\tiny ICCV'19} & ResNet-50 & 93.0 & 94.2 & 42.9 & 70.2 & -- & -- \\
 & CNN+MGTS~\cite{MGTS}\raisebox{1.6pt}{\tiny TIP'20} & VGG16$^{\P}$ & 83.3 & 83.9 & 32.8 & 72.1 & -- & -- \\
 & TCTS~\cite{TCTS}\raisebox{1.6pt}{\tiny CVPR'20} & ResNet-50 & 93.9 & 95.1 & 46.8 & 87.5 & -- & -- \\
 & IGPN~\cite{IGPN}\raisebox{1.6pt}{\tiny CVPR'20} & ResNet-50 & 90.3 & 91.4 & 47.2 & 87.0 & -- & -- \\
 & OR$^{\ddagger}$~\cite{OR}\raisebox{1.6pt}{\tiny TIP'21} & ResNet-101$^{\P}$ & 93.2 & 93.8 & 52.3 & 71.5 & -- & -- \\
\multirow{-8}{*}{\rotatebox{90}{two-step}} & BTCL~\cite{BTCL}\raisebox{1.6pt}{\tiny TMM'23} & ResNet-50 & 94.2 & 95.6 & 47.4 & 88.8 & -- & -- \\
\midrule
 & \href{https://github.com/ShuangLI59/person_search}{OIM}~\cite{OIM}\raisebox{1.6pt}{\tiny CVPR'17} & ResNet-50 & 75.5 & 78.7 & 21.3 & 49.9 & 27.5 & 70.1 \\
 & NPSM~\cite{NeuralPS}\raisebox{1.6pt}{\tiny ICCV'17} & ResNet-50 & 77.9 & 81.2 & 24.2 & 53.1 & -- & -- \\
 & RCAA~\cite{RCAA}\raisebox{1.6pt}{\tiny ECCV'18} & ResNet-50 & 79.3 & 81.3 & -- & -- & -- & -- \\
 & CTXG~\cite{CTXG}\raisebox{1.6pt}{\tiny CVPR'19} & ResNet-50 & 84.1 & 86.5 & 33.4 & 73.6 & -- & -- \\
 & QEEPS~\cite{QEEPS}\raisebox{1.6pt}{\tiny CVPR'19} & ResNet-50 & 88.9 & 89.1 & 37.1 & 76.7 & -- & -- \\
 & \href{https://github.com/dichen-cd/HOIM-PyTorch}{HOIM}~\cite{HOIM}\raisebox{1.6pt}{\tiny AAAI'20} & ResNet-50 & 89.7 & 90.8 & 39.8 & 80.4 & -- & -- \\
 & \href{https://github.com/zhongyingji/APNet}{APNet}~\cite{LSPS}\raisebox{1.6pt}{\tiny CVPR'20} & ResNet-50 & 88.9 & 89.3 & 41.9 & 81.4 & -- & -- \\
 & \href{https://github.com/dichen-cd/NAE4PS}{NAE}~\cite{NAE}\raisebox{1.6pt}{\tiny CVPR'20} & ResNet-50 & 91.5 & 92.4 & 43.3 & 80.9 & 30.5 & 73.8 \\
 & \href{https://github.com/dichen-cd/NAE4PS}{NAE+}~\cite{NAE}\raisebox{1.6pt}{\tiny CVPR'20} & ResNet-50 & 92.1 & 92.9 & 44.0 & 81.1 & 31.2 & 75.4 \\
 & \href{https://github.com/daodaofr/AlignPS}{AlignPS}~\cite{AlignPS}\raisebox{1.6pt}{\tiny CVPR'21} & ResNet-50 & 93.1 & 93.4 & 45.9 & 81.9 & 29.2 & 72.3 \\
 & \href{https://github.com/daodaofr/AlignPS}{AlignPS+}~\cite{AlignPS}\raisebox{1.6pt}{\tiny CVPR'21} & ResNet-50-DCN & 94.0 & 94.5 & 46.1 & 82.1 & 32.0 & 77.0 \\
 & \href{https://github.com/serend1p1ty/SeqNet}{SeqNet}~\cite{SeqNet}\raisebox{1.6pt}{\tiny AAAI'21} & ResNet-50 & 93.8 & 94.6 & 46.7 & 83.4 & 34.2 & 80.9 \\
 & \href{https://github.com/ChuchuHan/DMRNet}{DMRNet}~\cite{DMRNet}\raisebox{1.6pt}{\tiny AAAI'21} & ResNet-50 & 93.2 & 94.2 & 46.9 & 83.3 & -- & -- \\
 & DC-I-Net~\cite{DC-I-Net}\raisebox{1.6pt}{\tiny TPAMI'22} & ResNet-50 & 86.2 & 86.5 & 31.8 & 55.1 & -- & -- \\
 & \href{https://github.com/cvlab-yonsei/OIMNetPlus}{OIMNet++}~\cite{OIMNet++}\raisebox{1.6pt}{\tiny ECCV'22} & ResNet-50 & 93.1 & 93.9 & 46.8 & 83.9 & 33.3 & 82.1 \\
 & \href{https://github.com/mustansarfiaz/PS-ARM}{PS-ARM$^{\dagger}$}~\cite{ps_arm}\raisebox{1.6pt}{\tiny ACCV'22} & ResNet-50 & 95.2 & 96.1 & 52.6 & 88.1 & 34.7 & 81.7 \\
 & \href{https://github.com/Kitware/COAT}{COAT}~\cite{COAT}\raisebox{1.6pt}{\tiny CVPR'22} & ResNet-50 & 94.2 & 94.7 & 53.3 & 87.4 & 34.8 & 82.9 \\
\multirow{-18}{*}{\rotatebox{90}{one-step}} & \href{https://github.com/JialeCao001/PSTR}{PSTR}~\cite{PSTR}\raisebox{1.6pt}{\tiny CVPR'22} & PVTv2-B2 & 95.2 & 96.2 & 56.5 & 89.7 & 40.4 & 85.6 \\
\bottomrule
\end{tabular*}
\end{minipage}\hfill
\begin{minipage}[t]{0.493\textwidth}\vspace{0pt}
\begin{tabular*}{\linewidth}[t]{@{}c@{\hspace{0.5mm}}l@{\extracolsep{\fill}\hspace{0.9mm}}lcccccc@{}}
\toprule
 & & & \multicolumn{2}{c}{\makebox[0pt]{CUHK-SYSU}} & \multicolumn{2}{c}{\makebox[0pt]{PRW}} & \multicolumn{2}{r@{}}{\makebox[0pt][r]{\ourdataset{}}} \\
\cmidrule(lr){4-5} \cmidrule(lr){6-7} \cmidrule(l){8-9}
 & Method & Backbone & mAP & top-1 & mAP & top-1 & mAP & top-1 \\
\midrule
 & DMRNet++~\cite{DMRNet++}\raisebox{1.6pt}{\tiny TPAMI'23} & ResNet-50 & 94.4 & 95.5 & 51.0 & 86.8 & -- & -- \\
 & \href{https://github.com/yqc123456/HKD_for_person_search}{SeqNet+HKD}~\cite{HKD}\raisebox{1.6pt}{\tiny ACM MM'23} & ResNet-50 & 95.3 & 96.1 & 51.5 & 85.1 & 40.1 & 84.8 \\
 & \href{https://github.com/daodaofr/AlignPS}{ROI-AlignPS}~\cite{ROI-AlignPS}\raisebox{1.6pt}{\tiny IJCV'23} & ResNet-50 & 95.4 & 96.0 & 51.6 & 84.4 & 33.3 & 81.4 \\
 & \href{https://github.com/mustansarfiaz/SAT}{SAT}~\cite{SAT}\raisebox{1.6pt}{\tiny WACV'23} & ResNet-50 & 94.4 & 94.8 & 54.5 & 87.5 & 39.9 & 84.6 \\
 & \href{https://github.com/LukeJaffe/GFN}{SeqNeXt}~\cite{GFN}\raisebox{1.6pt}{\tiny WACV'23} & ConvNeXt-B & 96.1 & 96.5 & 57.6 & 89.5 & 43.4 & 86.7 \\
 & \href{https://github.com/LukeJaffe/GFN}{SeqNeXt+GFN$^{\ddagger}$}~\cite{GFN}\raisebox{1.6pt}{\tiny WACV'23} & ConvNeXt-B & 96.4 & 97.0 & 58.3 & \underline{92.4} & 43.6 & 87.3 \\
\rule{0pt}{2.0ex} & \href{https://github.com/tinyvision/SOLIDER-PersonSearch}{SOLIDER}~\cite{SOLIDER}\raisebox{1.6pt}{\tiny CVPR'23} & Swin-B$^{\P}$ & 94.9 & 95.5 & 59.7 & 86.8 & 31.9 & 82.1 \\
 & \href{https://github.com/zqx951102/AMPN}{AMPN$^{\dagger}$}~\cite{AMPN}\raisebox{1.6pt}{\tiny INS'24} & ResNet-50 & 95.2 & 95.9 & 52.4 & 88.2 & 32.7 & 78.9 \\
 & Tian \emph{et al.}~\cite{PretrainPS}\raisebox{1.6pt}{\tiny AAAI'24} & ResNet-50$^{\P}$ & 95.4 & 96.0 & 54.5 & 87.6 & -- & -- \\
 & PLIP~\cite{PLIP}\raisebox{1.6pt}{\tiny NeurIPS'24} & Swin-B$^{\P}$ & 96.6 & 97.5 & 57.8 & 90.3 & -- & -- \\
 & \href{https://github.com/whbdmu/SEAS}{SEAS}~\cite{SEAS}\raisebox{1.6pt}{\tiny IJCAI'24} & ConvNeXt-B & 97.1 & 97.8 & 60.5 & 89.5 & \underline{47.3} & 84.7 \\
\rule{0pt}{2.0ex} & \href{https://github.com/YizJia/DDPS}{DDPS}~\cite{DDPS}\raisebox{1.6pt}{\tiny TMM'25} & ResNet-18 & 92.6 & 93.5 & 41.9 & 79.6 & 31.9 & 79.3 \\
 & Son \emph{et al.}~\cite{Son2025Robust}\raisebox{1.6pt}{\tiny ICCV'25} & ResNet-50 & 94.3 & 94.9 & 47.0 & 84.0 & -- & -- \\
 & PSDiff~\cite{PSDiff}\raisebox{1.6pt}{\tiny TCSVT'25} & Swin-B & 95.7 & 96.3 & 57.1 & 88.1 & -- & -- \\
 & \href{https://github.com/LLNL/spnet}{SPNet}~\cite{SPNet}\raisebox{1.6pt}{\tiny WACV'25} & ConvNeXt-B & 95.9 & 96.6 & 58.9 & 89.7 & 41.5 & 86.9 \\
 & PAD~\cite{PAD}\raisebox{1.6pt}{\tiny TPAMI'25} & PVTv2-B2 & 96.5 & 96.8 & 59.8 & 90.7 & -- & -- \\
 & TIPS-lite~\cite{FDPS}\raisebox{1.6pt}{\tiny IJCV'25} & ConvNeXt-T & 95.7 & 96.0 & 59.9 & 89.8 & -- & -- \\
 & GMT~\cite{GMT}\raisebox{1.6pt}{\tiny TCSVT'25} & SOLIDER$^{\P}$ & 96.0 & 96.5 & 61.3 & 87.6 & -- & -- \\
 & \href{https://github.com/PerceptualAI-Lab/DiffPS}{DiffPS}~\cite{DiffPS}\raisebox{1.6pt}{\tiny ICCV'25} & SD-2.1 UNet$^{*}$ & \underline{97.8} & \underline{98.4} & \underline{62.0} & 91.0 & 43.5 & \underline{87.5} \\
\rule{0pt}{2.0ex} & CDCL~\cite{CDCL}\raisebox{1.6pt}{\tiny AAAI'26} & ResNet-50 & 94.4 & 94.7 & 54.0 & 85.8 & -- & -- \\
 & CLASP~\cite{CLASP}\raisebox{1.6pt}{\tiny TMM'26} & Swin-B$^{\P}$ & 96.1 & 96.4 & 60.8 & 87.8 & -- & -- \\
\multirow{-22}{*}{\rotatebox{90}{one-step}} & FSLoRA~\cite{FSLoRA}\raisebox{1.6pt}{\tiny CVPR'26} & VMamba & 96.6 & 97.0 & 61.3 & 89.5 & -- & -- \\
\midrule
 & \href{https://github.com/ZhengPeng7/GLCNet}{\ourmodelconf{}} & ResNet-50 & 95.6 & 96.1 & 47.0 & 85.5 & 45.9 & 85.6 \\
 & \href{https://github.com/ZhengPeng7/GLCNet-Plus}{\textbf{\ourmodel{}\beforelora{}}} & DINOv3-L$^{*}$ & 98.3 & 98.7 & 73.3 & \textbf{94.7} & 59.9 & 92.8 \\[-1.2ex] & & & $_{\pm0.1}$ & $_{\pm0.1}$ & $_{\pm0.2}$ & $_{\pm0.2}$ & $_{\pm0.3}$ & $_{\pm0.2}$ \\
 & \href{https://github.com/ZhengPeng7/GLCNet-Plus}{\textbf{\ourmodel{}}} & DINOv3-L$^{*}$ & \textbf{98.5} & \textbf{98.8} & \textbf{75.9} & 94.6 & \textbf{61.4} & \textbf{93.1} \\[-1.2ex] & & & $_{\pm0.1}$ & $_{\pm0.1}$ & $_{\pm0.2}$ & $_{\pm0.1}$ & $_{\pm0.6}$ & $_{\pm0.2}$ \\
\bottomrule
\end{tabular*}
\end{minipage}}\end{minipage}
\end{table*}
Following CUHK-SYSU, each test identity provides one query, searched in its own gallery of whole frames that mixes frames showing the query identity (43 positive boxes on average) with distractor frames; 99.4\% of the distractor frames come from movies other than the query's, but 84\% of the positive boxes come from the query's movie.
The standard gallery holds 2,000 frames, and larger galleries of up to 10,000 frames are also defined~\cite{GLCNet}; each gallery size has its own 1,000 queries, and any two sizes share only about one fifth of them.
The $N{=}10$ split shares 139 frames with the test set; the 116 test-identity boxes in them enter training as unlabeled boxes.

\section{Experiments}\label{sec:experiments}

\subsection{Datasets and Metrics}\label{sec:exp_datasets}

\textbf{CUHK-SYSU}~\cite{OIM} has 11,206 training frames with 5,532~identities, and 2,900~queries with 6,978 gallery frames for testing.
We use the default gallery size of 100 and, in the ablations, also 500.
\textbf{PRW}~\cite{PRW}, the primary benchmark of our ablations, has 5,704 training and 6,112 test frames with 2,057 queries; the gallery of a query consists of all test frames except its own.
For \textbf{\ourdataset{}} (\cref{sec:dataset}), we use the $N{=}10$ training split and a gallery size of 2,000, the setting of the main comparison in~\cite{GLCNet}.

We report the mAP and the top-1 accuracy as in prior person search work~\cite{OIM,SeqNet}.
Both are computed on detected boxes, and the AP of a query is scaled by the fraction of its GT boxes that are detected.
All results of our models are obtained without CBGM~\cite{SeqNet} or any other re-scoring step after matching; group context is part of the similarity of \cref{eq:similarity} and is computed for each box before any query is seen.

\subsection{Implementation Details}\label{sec:exp_impl}

\ourmodel{} uses the first 17 of the 24 blocks of DINOv3-L~\cite{DINOv3} as the backbone, frozen and adapted with LoRA, and fine-tunes the next two in the first-stage head and MPM; the constants of \cref{sec:method} are shared by all benchmarks.
Frames are scaled to fit within 900 pixels on the shorter side and 1500 on the longer (480 and 1280 on \ourdataset{}), in training and testing; random horizontal flipping is the only augmentation.
We train with SGD with Nesterov momentum 0.9, weight decay $5\times10^{-4}$, and a batch of 3 frames (5 on \ourdataset{}); training and inference use bfloat16 mixed precision.
The learning rate is 0.003 (0.005 on \ourdataset{}, scaled linearly with the batch size), warmed up linearly during the first epoch and divided by 10 after epochs 6, 8, and 7 on PRW, CUHK-SYSU, and \ourdataset{}, respectively; training lasts 12, 12, and 10~epochs.
At test time, the proposal network keeps 100 proposals; first-stage detections scoring above 0.5 are kept and filtered by non-maximum suppression at an IoU of 0.4, and the refined boxes at 0.5.
Other detection hyper-parameters follow SeqNet~\cite{SeqNet}.
All inference and training times are measured on one NVIDIA RTX 5090.
We measure inference one frame at a time on 500 PRW gallery frames sampled uniformly, with each model re-identifying its own detections; an inference time is the median over five runs of the per-frame median.

\begin{table*}[!t]
\centering
\caption{\textbf{Module ablation.} mAP and top-1 (\%); (500): CUHK-SYSU at gallery size 500}
\label{tab:ablation_modules}
\scriptsize
\setlength{\tabcolsep}{3pt}
\begin{tabularx}{\textwidth}{@{}>{\columncolor{white}[0pt][\tabcolsep]\raggedright\arraybackslash}Xcccccccccc>{\columncolor{white}[\tabcolsep][0pt]}c@{}}
\toprule
 &  &  &  &  & \multicolumn{2}{c}{PRW} & \multicolumn{3}{c}{CUHK-SYSU} & \grouplast{2}{\ourdataset{}} \\
\cmidrule(lr){6-7} \cmidrule(lr){8-10} \cmidrule(l){11-12}
Variant & Scene & Group & MPM & Identity & mAP & top-1 & mAP & top-1 & mAP (500) & mAP & top-1 \\
\midrule
\multicolumn{12}{@{}l}{\textit{(a) Adding modules to the base}} \\
Base &  &  &  &  & 56.28$_{\pm0.27}$ & 88.05$_{\pm0.50}$ & 94.05$_{\pm0.06}$ & 94.34$_{\pm0.16}$ & 91.29$_{\pm0.10}$ & 40.35$_{\pm0.31}$ & 86.43$_{\pm0.67}$ \\
+ scene & \checkmark &  &  &  & 54.79$_{\pm0.57}$ & 88.54$_{\pm0.38}$ & 94.88$_{\pm0.08}$ & 95.06$_{\pm0.14}$ & 93.09$_{\pm0.15}$ & 52.32$_{\pm0.25}$ & 89.93$_{\pm0.36}$ \\
+ group &  & \checkmark &  &  & 60.50$_{\pm0.22}$ & 92.59$_{\pm0.25}$ & 94.68$_{\pm0.17}$ & 95.56$_{\pm0.16}$ & 92.74$_{\pm0.14}$ & 39.84$_{\pm0.16}$ & 86.43$_{\pm0.31}$ \\
+ MPM &  &  & \checkmark &  & 69.37$_{\pm0.15}$ & 91.57$_{\pm0.22}$ & 98.13$_{\pm0.12}$ & 98.39$_{\pm0.12}$ & 96.98$_{\pm0.18}$ & 50.34$_{\pm0.39}$ & 91.08$_{\pm0.43}$ \\
+ identity &  &  &  & \checkmark & 59.74$_{\pm0.31}$ & 89.04$_{\pm0.28}$ & 93.67$_{\pm0.18}$ & 93.90$_{\pm0.28}$ & 90.67$_{\pm0.31}$ & 40.29$_{\pm0.19}$ & 86.28$_{\pm0.99}$ \\
\rowcolor{mygray} \ourmodel{}\beforelora{} & \checkmark & \checkmark & \checkmark & \checkmark & 73.33$_{\pm0.20}$ & 94.66$_{\pm0.18}$ & 98.34$_{\pm0.12}$ & 98.67$_{\pm0.14}$ & 97.74$_{\pm0.12}$ & 59.94$_{\pm0.29}$ & 92.75$_{\pm0.24}$ \\
\midrule
\multicolumn{12}{@{}l}{\textit{(b) Removing modules from \ourmodel{}\beforelora{}}} \\
\rowcolor{mygray} \ourmodel{}\beforelora{} & \checkmark & \checkmark & \checkmark & \checkmark & 73.33$_{\pm0.20}$ & 94.66$_{\pm0.18}$ & 98.34$_{\pm0.12}$ & 98.67$_{\pm0.14}$ & 97.74$_{\pm0.12}$ & 59.94$_{\pm0.29}$ & 92.75$_{\pm0.24}$ \\
w/o scene &  & \checkmark & \checkmark & \checkmark & 73.59$_{\pm0.16}$ & 94.46$_{\pm0.35}$ & 98.20$_{\pm0.15}$ & 98.53$_{\pm0.09}$ & 97.53$_{\pm0.12}$ & 51.02$_{\pm0.29}$ & 91.15$_{\pm0.45}$ \\
w/o group & \checkmark &  & \checkmark & \checkmark & 70.36$_{\pm0.23}$ & 92.22$_{\pm0.25}$ & 98.20$_{\pm0.07}$ & 98.38$_{\pm0.08}$ & 97.14$_{\pm0.15}$ & 61.04$_{\pm0.17}$ & 92.80$_{\pm0.41}$ \\
w/o MPM & \checkmark & \checkmark &  & \checkmark & 61.08$_{\pm1.29}$ & 92.76$_{\pm0.21}$ & 94.75$_{\pm0.12}$ & 95.50$_{\pm0.27}$ & 93.20$_{\pm0.20}$ & 51.14$_{\pm0.29}$ & 90.53$_{\pm0.51}$ \\
w/o identity & \checkmark & \checkmark & \checkmark &  & 71.90$_{\pm0.79}$ & 94.57$_{\pm0.25}$ & 98.34$_{\pm0.06}$ & 98.75$_{\pm0.13}$ & 97.80$_{\pm0.04}$ & 59.06$_{\pm0.37}$ & 92.43$_{\pm0.33}$ \\
\bottomrule
\end{tabularx}
\end{table*}
Accuracy results of our models are the mean and standard deviation over four seeds unless stated otherwise; the examples in \cref{sec:exp_qual} are from one model per benchmark.

\subsection{Comparison with the State of the Art}\label{sec:exp_sota}

\cref{tab:sota} lists representative methods with published results on CUHK-SYSU or PRW; \ourmodel{} surpasses each of them in every column, as does \ourmodel{}\beforelora{}, the model on which the ablations are run (\cref{tab:ablation_modules}).
On PRW, \ourmodel{} reaches 75.9 mAP and 94.6 top-1, 13.9 mAP above the best previous method in the table, DiffPS~\cite{DiffPS} (62.0), and 2.2 top-1 above SeqNeXt+GFN~\cite{GFN} (92.4).
\begin{table}[!t]
\centering
\caption{\textbf{\ourdataset{} under three training splits and three gallery sizes.} mAP and top-1 (\%); the query sets of the three gallery sizes overlap only in part (\cref{sec:dataset})}
\label{tab:movienet_settings}
\scriptsize
\setlength{\tabcolsep}{1.5pt}
\begin{tabular*}{\columnwidth}{@{}l@{\extracolsep{\fill}}rcccccc@{}}
\toprule
 & & \multicolumn{2}{c}{$N{=}10$} & \multicolumn{2}{c}{$N{=}30$} & \grouplast{2}{$N{=}70$} \\
\cmidrule(lr){3-4} \cmidrule(lr){5-6} \cmidrule(l){7-8}
Method & Gallery & mAP & top-1 & mAP & top-1 & mAP & top-1 \\
\midrule
 & 2,000 & 45.9 & 85.6 & 53.6 & 89.4 & 55.5 & 88.6 \\
 & 4,000 & 41.5 & 82.4 & 50.0 & 87.6 & 51.1 & 87.8 \\
\multirow{-3}{*}{\ourmodelconf{}~\cite{GLCNet}} & 10,000 & 34.4 & 78.5 & 42.7 & 84.7 & 44.4 & 85.7 \\
\midrule
 & 2,000 & 61.4$_{\pm0.6}$ & 93.1$_{\pm0.2}$ & 65.1$_{\pm0.5}$ & 93.1$_{\pm0.3}$ & 66.9$_{\pm0.2}$ & 93.7$_{\pm0.3}$ \\
 & 4,000 & 58.5$_{\pm0.3}$ & 92.7$_{\pm0.4}$ & 62.7$_{\pm0.4}$ & 93.0$_{\pm0.5}$ & 64.2$_{\pm0.3}$ & 92.6$_{\pm0.2}$ \\
\multirow{-3}{*}{\ourmodel{}} & 10,000 & 53.7$_{\pm0.2}$ & 91.8$_{\pm0.3}$ & 58.6$_{\pm0.4}$ & 92.6$_{\pm0.6}$ & 60.4$_{\pm0.4}$ & 92.3$_{\pm0.6}$ \\
\bottomrule
\end{tabular*}
\end{table}
On CUHK-SYSU, it raises the best mAP in the table from 97.8 to 98.5 and the best top-1 from 98.4 to 98.8.
Relative to \ourmodelconf{}, the mAP rises from 47.0 to 75.9 on PRW and from 95.6 to 98.5 on CUHK-SYSU.
On \ourdataset{}, \cite{GLCNet} reports OIM, NAE, NAE+, SeqNet, and \ourmodelconf{}. We retrain the following methods with their released code on the $N{=}10$ split and report one run each: AlignPS and AlignPS+~\cite{AlignPS}, OIMNet++~\cite{OIMNet++}, PS-ARM~\cite{ps_arm}, COAT~\cite{COAT}, PSTR~\cite{PSTR}, HKD~\cite{HKD}, ROI-AlignPS~\cite{ROI-AlignPS}, SAT~\cite{SAT}, SeqNeXt~\cite{GFN} (evaluated without and with GFN), SOLIDER~\cite{SOLIDER}, AMPN~\cite{AMPN}, SEAS~\cite{SEAS}, DDPS~\cite{DDPS}, SPNet~\cite{SPNet}, and DiffPS~\cite{DiffPS}. Dataset-dependent settings, such as maximum input size, number of epochs, and learning rate schedule, are those of \ourmodel{} (\cref{sec:exp_impl}); the others, such as batch size and base learning rate, follow each release, except that AlignPS and AlignPS+ use the gradient clipping of ROI-AlignPS; the HKD and DDPS teachers follow their released schedules. On \ourdataset{} (\cref{tab:sota}), \ourmodel{} reaches 61.4 mAP and 93.1~top-1, against 47.3 mAP for SEAS and 87.5 top-1 for DiffPS, the best mAP and top-1 of these methods, and 45.9 and 85.6 for \ourmodelconf{}.
PoPS~\cite{PoPS} and DIAP~\cite{DIAP} also use \ourdataset{}, but for continual learning.

\begin{figure}[!t]
\centering
\includegraphics[width=\linewidth]{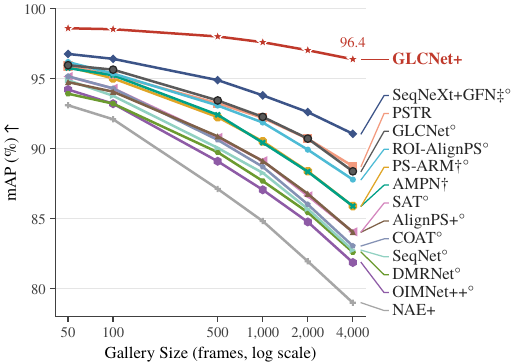}
\caption{\textbf{mAP on CUHK-SYSU versus gallery size.} $^{\dagger}$, $^{\ddagger}$: as in \cref{tab:sota}; $^{\circ}$: other methods evaluated by us with their released weights. All methods since 2024 in \cref{tab:sota} with released CUHK-SYSU weights are included.}
\label{fig:cuhk_gallery_size}
\end{figure}
\ourmodel{} builds on DINOv3-L, which is pre-trained without labels on a large general-purpose image collection, not counted as extra training data in \cref{tab:sota}, and is much larger than the ResNet-50 of most entries (\cref{sec:base} explains why it has no ResNet-50 variant); the best previous method in every column uses a backbone larger than ResNet-50, and \cref{sec:exp_efficiency} quantifies the cost.

\begin{table}[!t]
\centering
\caption{\textbf{MPM ablation.} mAP (\%); otherwise as in \cref{tab:ablation_modules}}
\label{tab:ablation_mpm}
\scriptsize
\setlength{\tabcolsep}{3pt}
\begin{tabularx}{\columnwidth}{@{}>{\columncolor{white}[0pt][\tabcolsep]\raggedright\arraybackslash}Xcc>{\columncolor{white}[\tabcolsep][0pt]}c@{}}
\toprule
Variant & PRW & CUHK-SYSU & \ourdataset{} \\
\midrule
\multicolumn{4}{@{}l}{\textit{(a) Source of the gain, on the base}} \\
Base & 56.28$_{\pm0.27}$ & 94.05$_{\pm0.06}$ & 40.35$_{\pm0.31}$ \\
Wider embedding (512-d) & 57.76$_{\pm0.17}$ & 94.74$_{\pm0.16}$ & 41.15$_{\pm0.50}$ \\
Parts without blocks & 56.35$_{\pm0.16}$ & 94.50$_{\pm0.15}$ & 40.86$_{\pm0.24}$ \\
\rowcolor{mygray} MPM & 69.37$_{\pm0.15}$ & 98.13$_{\pm0.12}$ & 50.34$_{\pm0.39}$ \\
\midrule
\multicolumn{4}{@{}l}{\textit{(b) Partition into parts, on the base}} \\
Three whole-grid poolings & 68.28$_{\pm0.13}$ & 97.88$_{\pm0.07}$ & 50.43$_{\pm0.10}$ \\
\rowcolor{mygray} Six stripes & 69.37$_{\pm0.15}$ & 98.13$_{\pm0.12}$ & 50.34$_{\pm0.39}$ \\
\midrule
\multicolumn{4}{@{}l}{\textit{(c) RoI token sampling, on \ourmodel{}\beforelora{}}} \\
\rowcolor{mygray} Nearest token & 73.33$_{\pm0.20}$ & 98.34$_{\pm0.12}$ & 59.94$_{\pm0.29}$ \\
Bilinear & 72.59$_{\pm0.52}$ & 98.20$_{\pm0.07}$ & 59.52$_{\pm0.30}$ \\
\bottomrule
\end{tabularx}
\end{table}
\cref{tab:movienet_settings} covers the three training splits defined with the dataset~\cite{GLCNet} and three gallery sizes of \ourdataset{}.
On the standard gallery of 2,000 frames, \ourmodel{} reaches 61.4, 65.1, and 66.9 mAP with $N{=}10$, 30, and 70, which is 15.5, 11.5, and 11.4 above \ourmodelconf{}, respectively.
On the galleries of 4,000 and 10,000~frames, it reaches 58.5 and 53.7 mAP with $N{=}10$.

\cref{fig:cuhk_gallery_size} grows the CUHK-SYSU gallery from 50 to 4,000 frames.
A larger gallery makes the search harder, and the mAP of all methods in the figure falls as the gallery grows.
\ourmodel{} has the highest mAP at every gallery size and its mAP falls the least, from 98.6 to 96.4, less than half the drop of any other method in the figure.
Even at the smallest gallery, the highest mAP among the other methods in the figure is only 96.8.

\subsection{Ablation Studies}\label{sec:exp_ablation}

The ablations use \ourmodel{}\beforelora{} unless stated otherwise; \cref{sec:exp_addons} adds LoRA to it, giving \ourmodel{}, and varies the backbone size; \cref{sec:exp_final} analyzes \ourmodel{}.
Each mean$_{\pm\text{std}}$ mAP or top-1 cell averages four seeds; unless stated otherwise, results are compared only within a block. Paired changes are measured on the same models; two rows of a table may average different models.

\subsubsection{Contribution of the Four Modules}\label{sec:exp_modules}

The base is the framework of \cref{sec:base} with only the box segment of \cref{eq:embedding}, trained with $\mathcal{L}_{\text{OIM}}$, which every variant keeps; adding or removing identity context adds or removes only its cross-batch memory with $\mathcal{L}_{\text{XBM}}$ and $\mathcal{L}_{\lambda\text{AP}}$.
\cref{tab:ablation_modules}(a) adds each module alone to it, and (b) removes each one from \ourmodel{}\beforelora{}.
Group context acts only at test time.
Scene context alone adds 11.97 mAP on \ourdataset{}, and group context reaches 60.50 on PRW and 94.68 on CUHK-SYSU (56.28 and 94.05 for the base).
MPM alone adds 13.09 mAP on PRW, 4.08 on CUHK-SYSU, and 9.99 on \ourdataset{}.
The base with the continued pre-trained blocks but without the partition into parts already reaches 68.28 on PRW (three whole-grid poolings, \cref{tab:ablation_mpm}(b)), a stronger baseline on the same backbone.
Identity context alone adds 3.46 on PRW, with CUHK-SYSU at 93.67.
The four together reach 73.33, 98.34, and 59.94 (\ourmodel{}\beforelora{}).

In (b), removing scene context lowers \ourdataset{} by 8.92 to 51.02, with PRW at 73.59, and removing group context lowers PRW to 70.36 but raises \ourdataset{} by 1.10 to 61.04.
Removing MPM gives 61.08, 94.75, and 51.14, and removing identity context lowers PRW to 71.90.

In summary, scene context acts mainly on \ourdataset{}, group context mainly on PRW, MPM on every benchmark, and identity context also mainly on PRW.
\begin{table}[!t]
\centering
\caption{\textbf{Group context ablation.} mAP (\%); (b): paired change relative to the adopted scoring; otherwise as in \cref{tab:ablation_modules}}
\label{tab:ablation_group}
\scriptsize
\setlength{\tabcolsep}{3pt}
\begin{tabularx}{\columnwidth}{@{}>{\columncolor{white}[0pt][\tabcolsep]}XN{$-$0.42$_{\pm0.02}$}N{$-$0.03$_{\pm0.04}$}N{$-$0.10$_{\pm0.06}$}E{$-$1.58$_{\pm0.03}$}@{}}
\toprule
Variant & \multicolumn{1}{c}{PRW} & \multicolumn{1}{c}{CUHK-SYSU} & \multicolumn{1}{c}{\makecell{CUHK-SYSU\\(500)}} & \multicolumn{1}{c@{}}{\ourdataset{}} \\
\midrule
\multicolumn{5}{@{}l}{\textit{(a) Segments, on the base}} \\
Base & 56.28$_{\pm0.27}$ & 94.05$_{\pm0.06}$ & 91.29$_{\pm0.10}$ & 40.35$_{\pm0.31}$ \\
Only \emph{all} & 58.90$_{\pm0.29}$ & 94.36$_{\pm0.10}$ & 92.15$_{\pm0.14}$ & 40.18$_{\pm0.16}$ \\
Only \emph{near} & 59.26$_{\pm0.22}$ & 94.64$_{\pm0.16}$ & 92.49$_{\pm0.10}$ & 40.20$_{\pm0.16}$ \\
\rowcolor{mygray}
Both segments & 60.50$_{\pm0.22}$ & 94.68$_{\pm0.17}$ & 92.74$_{\pm0.14}$ & 39.84$_{\pm0.16}$ \\
\midrule
\multicolumn{5}{@{}l}{\textit{(b) One change to the scoring of \ourmodel{}\beforelora{}}} \\
\rowcolor{mygray}
\ourmodel{}\beforelora{} & 73.33$_{\pm0.20}$ & 98.34$_{\pm0.12}$ & 97.74$_{\pm0.12}$ & 59.94$_{\pm0.29}$ \\
Binary weights & $-$0.42$_{\pm0.02}$ & $-$0.03$_{\pm0.04}$ & $-$0.10$_{\pm0.06}$ & $+$0.33$_{\pm0.02}$ \\
Scene segment kept & 0.00$_{\pm0.01}$ & 0.00$_{\pm0.00}$ & $-$0.03$_{\pm0.01}$ & $-$1.58$_{\pm0.03}$ \\
\bottomrule
\end{tabularx}
\end{table}
On PRW, scene context changes the mAP by $-1.49$ in (a) and does not raise it in (b), and on \ourdataset{}, group context lowers it in both blocks: 39.84 against 40.35 in (a) and 59.94 against 61.04 in (b).
On CUHK-SYSU, identity context lowers it in (a) (\cref{sec:limitations}).

\subsubsection{Scene Context}\label{sec:exp_scene}

Scene context acts mainly on \ourdataset{}: in the model with the other three modules, it raises the mAP from 51.02 to 59.94 (\cref{tab:ablation_modules}(b)).
Dropping the scene term of \cref{eq:decomposition} at test time yields 48.93, below the model trained without scene context: the gain comes from comparing the scene vectors of the two frames at test time.
The added width does not explain it: on the base, a 512-dimensional embedding without new input adds 0.80 mAP on \ourdataset{} (\cref{tab:ablation_mpm}(a)), and the 128-dimensional scene segment adds 11.97 (\cref{tab:ablation_modules}(a)); in the model with the other three modules (\cref{tab:ablation_modules}(b)), a 128-dimensional box-feature segment in its place gives 51.24, close to the 51.02 without it.
We replace the distractor frames of \ourdataset{}, almost all from other movies (\cref{sec:dataset}), with all test frames of the query's movie. Scene context then lowers the base from 45.18 to 43.97 mAP and the model with the other three modules from 52.75 to 51.23, but it raises the base from 40.35 to 52.32 on the standard gallery.
It thus helps by telling the query's scene from those of other movies, but not within one movie; consistent with this, on PRW, with its six fixed cameras (\cref{fig:dataset}(c)), it does not raise the mAP in the model with the other three modules.

\subsubsection{Group Context}\label{sec:exp_group}

\cref{tab:ablation_group} examines the design of group context.
We evaluate trained models without retraining: the base in (a) and \ourmodel{}\beforelora{} in (b).

\textbf{Segments and scoring.}
On the base (\cref{tab:ablation_group}(a)), the \emph{all} and \emph{near} segments alone reach 58.90 and 59.26 on PRW, and the two together 60.50.
\cref{tab:ablation_group}(b) changes one element of the scoring of \ourmodel{}\beforelora{} at a time and reports the paired change over 12 models (four seeds on each benchmark).
Replacing the decaying neighbor weights of \cref{eq:near} by binary neighbor weights (1 if $\Delta x_{ij}<\tau_x h_i$ and $|\ln(h_j/h_i)|<\tau_h$, else 0) changes PRW by $-0.42$ and \ourdataset{} by $+0.33$, and keeping the scene segment in the projection of \cref{eq:project} changes \ourdataset{} by $-1.58$.

\begin{figure}[!t]
\centering
\includegraphics[width=\linewidth]{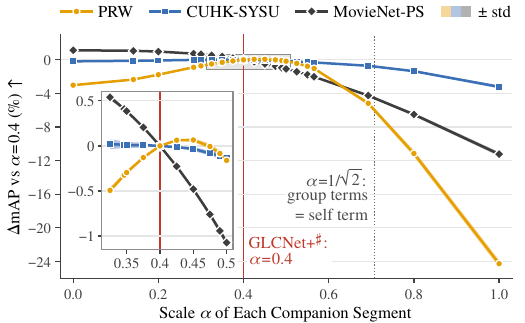}
\caption{\textbf{Sensitivity to the scale $\alpha$.} Paired mAP change relative to $\alpha{=}0.4$ on \ourmodel{}\beforelora{}
(mean, band: $\pm$\,std${}\leq 0.43$, mostly hidden by the lines).}
\label{fig:group_scale}
\end{figure}

\textbf{Scale.}
\cref{fig:group_scale} varies the scale $\alpha$ of the companion segments in \cref{eq:testdescriptor} and plots the paired change relative to $\alpha{=}0.4$.
On PRW, the mAP is highest slightly above 0.4 and falls on both sides, whereas on \ourdataset{} it rises steadily as $\alpha$ decreases, in line with group context lowering the mAP there (\cref{sec:exp_modules}).
At $\alpha$ of 0.5 and above, the mAP on all three benchmarks is below that at $\alpha{=}0.4$.
The value 0.4 was fixed before this study.

\subsubsection{Multi-Part Matching}\label{sec:exp_mpm}

Most of the gain of MPM comes from continuing the pre-trained transformer blocks on the tokens of each person box; the partition into parts adds a smaller amount on PRW and CUHK-SYSU (\cref{tab:ablation_mpm}).
On PRW (\cref{tab:ablation_mpm}(a)), the parts pooled without the blocks reach 56.35 and a 512-dimensional embedding without new input 57.76, against 56.28 for the base and 69.37 with MPM.
The six stripes are above three poolings of the whole grid with the same total width on PRW (69.37 against 68.28) and CUHK-SYSU (98.13 against 97.88) and below them on \ourdataset{} (50.34 against 50.43; \cref{tab:ablation_mpm}(b)).
In \ourmodel{}\beforelora{}, nearest-token instead of bilinear RoI token sampling gives 73.33 against 72.59 on PRW (\cref{tab:ablation_mpm}(c)).

\subsubsection{Identity Context}\label{sec:exp_identity}

Identity context improves PRW (\cref{tab:ablation_identity}): on the base, XBM raises the mAP from 56.28 to 58.91, and the $\lambda$-AP loss on top of it to 59.74.
The benefit is mainly on PRW: along the same chain, CUHK-SYSU goes from 94.05 to 93.94 and 93.67, \ourdataset{} from 40.35 to 40.84 and 40.29, and removing identity context from \ourmodel{}\beforelora{} lowers \ourdataset{} from 59.94 to 59.06 (\cref{tab:ablation_modules}(b)).
PRW has 30.8 training frames per identity on average, \ourdataset{} 9.6, and CUHK-SYSU 2.7, with $\sim$55\% of its identities in at most two frames, so the memory often holds no other frame of the same identity~there.

\subsection{LoRA and Backbone Size}\label{sec:exp_addons}

\textbf{LoRA.}
With LoRA in the last $D{=}8$ blocks of the backbone (\cref{tab:lora}), \ourmodel{} reaches 75.90 mAP on PRW against 73.33 for \ourmodel{}\beforelora{} ($D{=}0$), 98.49 against 98.34 on CUHK-SYSU, and 61.38 against 59.94 on \ourdataset{}.
The PRW mAP is 73.33, 75.05, and 75.90 for $D$ of 0, 4, and 8.
\begin{table}[!t]
\centering
\caption{\textbf{Identity context ablation.} On the base. XBM: cross-batch memory with $\mathcal{L}_{\text{XBM}}$. mAP (\%); otherwise as in \cref{tab:ablation_modules}}
\label{tab:ablation_identity}
\scriptsize
\setlength{\tabcolsep}{3pt}
\begin{tabularx}{\columnwidth}{@{}>{\columncolor{white}[0pt][\tabcolsep]\raggedright\arraybackslash}Xcc>{\columncolor{white}[\tabcolsep][0pt]}c@{}}
\toprule
Variant & PRW & CUHK-SYSU & \ourdataset{} \\
\midrule
Base & 56.28$_{\pm0.27}$ & 94.05$_{\pm0.06}$ & 40.35$_{\pm0.31}$ \\
+ XBM & 58.91$_{\pm0.23}$ & 93.94$_{\pm0.06}$ & 40.84$_{\pm0.23}$ \\
\rowcolor{mygray} + XBM + $\lambda$-AP & 59.74$_{\pm0.31}$ & 93.67$_{\pm0.18}$ & 40.29$_{\pm0.19}$ \\
\bottomrule
\end{tabularx}
\end{table}
Peak training memory grows from 9.81~GB to 16.04~GB at $D{=}8$ ($\sim$64\%).
Going on to $D{=}17$ raises it to 20.77~GB and the inference time from 36.9 to 38.3~ms, and training diverged in 5 of its 8 runs: the low-rank update of the first block keeps growing (traced on DINOv3-S+). We adopt $D{=}8$.

\begin{table}[!t]
\centering
\caption{\textbf{LoRA on the backbone.} In the last $D$ of the 17 frozen DINOv3-L blocks; mAP (\%);
costs on PRW; (500) as in \cref{tab:ablation_modules}}
\label{tab:lora}
\scriptsize
\setlength{\tabcolsep}{8pt}
\begin{tabularx}{\columnwidth}{@{}>{\columncolor{white}[0pt][\tabcolsep]\centering\arraybackslash}X N{73.33$_{\pm0.20}$}cc>{\columncolor{white}[\tabcolsep][0pt]}c@{}}
\toprule
$D$ & \multicolumn{1}{c}{PRW} & CUHK-SYSU & CUHK-SYSU (500) & \ourdataset{} \\
\midrule
\multicolumn{5}{@{}l}{\textit{Over $D$ ($D{=}0$: \ourmodel{}\beforelora{}; $D{=}8$: \ourmodel{})}} \\
0 & 73.33$_{\pm0.20}$ & 98.34$_{\pm0.12}$ & 97.74$_{\pm0.12}$ & 59.94$_{\pm0.29}$ \\
4 & 75.05$_{\pm0.08}$ & 98.46$_{\pm0.08}$ & 98.01$_{\pm0.12}$ & 60.73$_{\pm0.39}$ \\
\rowcolor{mygray}
8 & 75.90$_{\pm0.15}$ & 98.49$_{\pm0.10}$ & 97.99$_{\pm0.12}$ & 61.38$_{\pm0.56}$ \\
\midrule
$D$ & \multicolumn{1}{c}{\makecell{Train mem.\\(GB)}} & \makecell{Train\\(s/it)} & \makecell{MACs\\(G)} & \makecell{Infer.\\(ms/frame)} \\
\midrule
0 & 9.81$_{\pm0.00}$ & 0.191$_{\pm0.001}$ & 2,323.3 & 34.2 \\
4 & 13.30$_{\pm0.03}$ & 0.242$_{\pm0.002}$ & 2,328.6 & 36.2 \\
\rowcolor{mygray}
8 & 16.04$_{\pm0.18}$ & 0.269$_{\pm0.008}$ & 2,333.9 & 36.9 \\
\bottomrule
\end{tabularx}
\end{table}
\textbf{Backbone size.}
\cref{tab:backbone} swaps the backbone of \ourmodel{}
\begin{figure*}[!t]
\centering
\includegraphics[width=\linewidth]{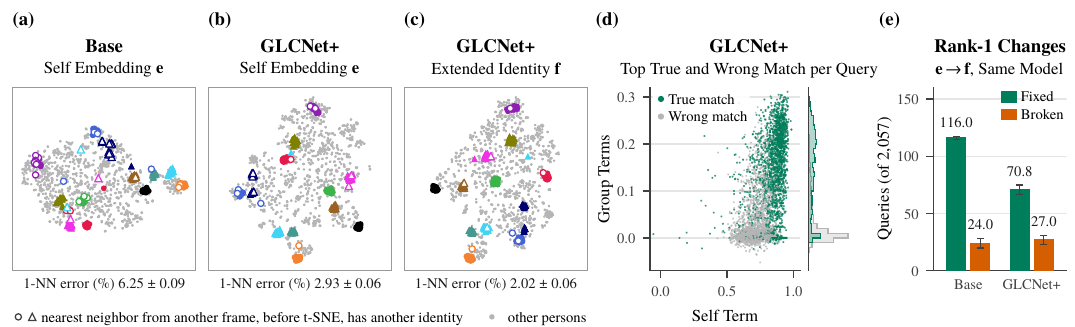}
\caption{\textbf{Identity separation and the effect of group context on PRW.}
(a)--(c)~t-SNE~\cite{tSNE} of the same test persons; (b)--(d): one model.
Colors in (a)--(c): 12~identities (shapes help tell them apart); gray points are never drawn hollow.
(d)~Self term $d_0$ and group terms $d_1{+}d_2$ of \cref{eq:segments} at the highest-ranked true and wrong matches under $d_0$; right: histograms of $d_1{+}d_2$.
(e)~Queries whose \mbox{rank-1} detection turns from a wrong to a true match (fixed) or from a true to a wrong match (broken).
1-NN error and (e): mean $\pm$ std.}
\label{fig:feature_space}
\end{figure*}
(upper block; LoRA in the last half of the frozen blocks of each backbone, $D{=}8$ for DINOv3-L) and of \ourmodel{}\beforelora{} (lower block), without re-tuning any design choice made with DINOv3-L.
In \ourmodel{}, the PRW mAP increases with the size, from 65.62 with DINOv3-S and 67.15 with DINOv3-S+ to 75.90 with DINOv3-L and 78.51 with DINOv3-H+; DINOv3-H+ also raises \ourdataset{} to 63.75, against 61.38 with DINOv3-L.
DINOv3-7B, trained on PRW only (two seeds), reaches 79.95 there, with 5,225~M parameters and an inference time of 407.5~ms; its peak training memory is 98.7~GB, against 42.8~GB without LoRA.

\subsection{Analysis of \ourmodel{}}\label{sec:exp_final}

\textbf{Removing modules.}
\cref{tab:final_leave_one_out} removes each module from \ourmodel{}.
\begin{table}[!t]
\centering
\caption{\textbf{Backbone size.} mAP (\%).
Params: whole model, frozen backbone included; inference time as in
\cref{tab:lora}; (500) as in \cref{tab:ablation_modules}}
\label{tab:backbone}
\scriptsize
\setlength{\tabcolsep}{1.8pt}
\begin{tabularx}{\columnwidth}{@{}>{\columncolor{white}[0pt][\tabcolsep]}X N{653}cccc>{\columncolor{white}[\tabcolsep][0pt]}c@{}}
\toprule
Size & \multicolumn{1}{c}{\makecell{Params\\(M)}} & \makecell{Infer.\\(ms/frame)} & PRW & CUHK-SYSU & \makecell{CUHK-SYSU\\(500)} & \ourdataset{} \\
\midrule
\multicolumn{7}{@{}l}{\textit{\ourmodel{} ($D$: last half of the frozen blocks)}} \\
S & 20 & 11.7 & 65.62$_{\pm0.19}$ & 96.44$_{\pm0.18}$ & 95.07$_{\pm0.25}$ & 54.01$_{\pm0.39}$ \\
S+ & 26 & 12.6 & 67.15$_{\pm0.49}$ & 97.06$_{\pm0.13}$ & 95.88$_{\pm0.20}$ & 54.33$_{\pm0.46}$ \\
B & 79 & 17.8 & 69.53$_{\pm0.36}$ & 97.32$_{\pm0.14}$ & 96.32$_{\pm0.17}$ & 57.05$_{\pm0.35}$ \\
\rowcolor{mygray}
L & 254 & 36.9 & 75.90$_{\pm0.15}$ & 98.49$_{\pm0.10}$ & 97.99$_{\pm0.12}$ & 61.38$_{\pm0.56}$ \\
H+ & 653 & 71.4 & 78.51$_{\pm0.17}$ & 98.62$_{\pm0.07}$ & 98.22$_{\pm0.06}$ & 63.75$_{\pm0.21}$ \\
\midrule
\multicolumn{7}{@{}l}{\textit{\ourmodel{}\beforelora{} ($D{=}0$)}} \\
S & 20 & 11.6 & 59.32$_{\pm0.79}$ & 95.71$_{\pm0.26}$ & 94.24$_{\pm0.15}$ & 52.40$_{\pm0.30}$ \\
S+ & 26 & 12.9 & 63.38$_{\pm0.42}$ & 96.41$_{\pm0.18}$ & 94.97$_{\pm0.22}$ & 53.10$_{\pm0.44}$ \\
B & 78 & 18.2 & 65.74$_{\pm0.47}$ & 96.80$_{\pm0.14}$ & 95.59$_{\pm0.18}$ & 55.73$_{\pm0.51}$ \\
\rowcolor{mygray}
L & 252 & 34.2 & 73.33$_{\pm0.20}$ & 98.34$_{\pm0.12}$ & 97.74$_{\pm0.12}$ & 59.94$_{\pm0.29}$ \\
H+ & 649 & 67.9 & 75.52$_{\pm0.34}$ & 98.40$_{\pm0.06}$ & 97.96$_{\pm0.10}$ & 62.11$_{\pm0.65}$ \\
\bottomrule
\end{tabularx}
\end{table}
Removing scene context lowers \ourdataset{} by 2.85 to 58.53, with PRW at 75.93, and removing group context lowers PRW from 75.90 to 73.21 but raises \ourdataset{} from 61.38 to 63.37.
Removing MPM gives 70.09, 96.59, and 56.57, the largest mAP loss on all three benchmarks, and removing identity context lowers PRW to 73.67.
\begin{table*}[!t]
\centering
\caption{\textbf{Removing modules from \ourmodel{}.} mAP and top-1 (\%); otherwise as in \cref{tab:ablation_modules}}
\label{tab:final_leave_one_out}
\scriptsize
\setlength{\tabcolsep}{3pt}
\begin{tabularx}{\textwidth}{@{}>{\columncolor{white}[0pt][\tabcolsep]\raggedright\arraybackslash}Xcccccccccc>{\columncolor{white}[\tabcolsep][0pt]}c@{}}
\toprule
 &  &  &  &  & \multicolumn{2}{c}{PRW} & \multicolumn{3}{c}{CUHK-SYSU} & \grouplast{2}{\ourdataset{}} \\
\cmidrule(lr){6-7} \cmidrule(lr){8-10} \cmidrule(l){11-12}
Variant & Scene & Group & MPM & Identity & mAP & top-1 & mAP & top-1 & mAP (500) & mAP & top-1 \\
\midrule
\rowcolor{mygray} \ourmodel{} & \checkmark & \checkmark & \checkmark & \checkmark & 75.90$_{\pm0.15}$ & 94.64$_{\pm0.10}$ & 98.49$_{\pm0.10}$ & 98.77$_{\pm0.09}$ & 97.99$_{\pm0.12}$ & 61.38$_{\pm0.56}$ & 93.10$_{\pm0.24}$ \\
w/o scene &  & \checkmark & \checkmark & \checkmark & 75.93$_{\pm0.25}$ & 94.70$_{\pm0.44}$ & 98.45$_{\pm0.09}$ & 98.69$_{\pm0.15}$ & 97.90$_{\pm0.09}$ & 58.53$_{\pm0.34}$ & 92.68$_{\pm0.46}$ \\
w/o group & \checkmark &  & \checkmark & \checkmark & 73.21$_{\pm0.08}$ & 92.74$_{\pm0.15}$ & 98.42$_{\pm0.09}$ & 98.59$_{\pm0.13}$ & 97.56$_{\pm0.13}$ & 63.37$_{\pm0.28}$ & 93.05$_{\pm0.57}$ \\
w/o MPM & \checkmark & \checkmark &  & \checkmark & 70.09$_{\pm0.38}$ & 93.75$_{\pm0.15}$ & 96.59$_{\pm0.11}$ & 97.26$_{\pm0.13}$ & 95.71$_{\pm0.17}$ & 56.57$_{\pm0.64}$ & 91.30$_{\pm0.34}$ \\
w/o identity & \checkmark & \checkmark & \checkmark &  & 73.67$_{\pm0.69}$ & 94.48$_{\pm0.25}$ & 98.51$_{\pm0.05}$ & 98.85$_{\pm0.12}$ & 98.04$_{\pm0.06}$ & 60.85$_{\pm0.36}$ & 92.78$_{\pm0.22}$ \\
Base w/ LoRA &  &  &  &  & 63.92$_{\pm0.26}$ & 89.37$_{\pm0.50}$ & 96.45$_{\pm0.14}$ & 96.64$_{\pm0.22}$ & 95.12$_{\pm0.17}$ & 56.28$_{\pm0.57}$ & 90.80$_{\pm0.99}$ \\
\bottomrule
\end{tabularx}
\end{table*}
\begin{figure*}[!t]
\centering
\includegraphics[width=\linewidth]{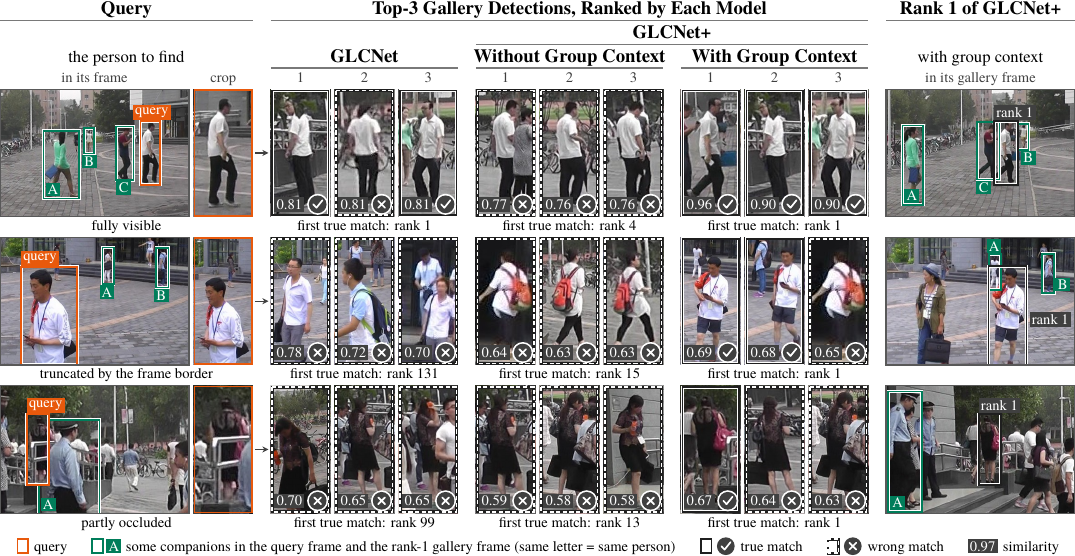}
\caption{\textbf{Qualitative results on PRW~\cite{PRW}.}
Top-3 gallery detections, ranked by \ourmodelconf{} (released weights, its own detections) and by \ourmodel{} without and with group context (same model, same detections). Similarity: \cref{eq:similarity} for \ourmodel{} ($d_0$ without group context); \ourmodelconf{} has its own.}
\label{fig:qual}
\end{figure*}%
With all four removed, the results are 63.92, 96.45, and 56.28.

\textbf{Feature space.}
The t-SNE~\cite{tSNE} panels of \cref{fig:feature_space} sample the PRW test boxes (GT) that both the base and \ourmodel{} detect (IoU $\ge 0.5$; embeddings without the detection score), with 12 identities drawn at random from the query identities with at least 20 boxes in at least three cameras; as group context acts only at test time, each model, the base included, has both $\mathbf{e}$ and $\mathbf{f}$.
The 1-NN error is computed over all GT boxes that both models detect and whose identity appears in at least two frames (18,682 to 18,728 per model pair): it is the share of them whose nearest neighbor from another frame has another identity.
In the self embedding of the base, several identities split into scattered points that lie among other identities (\cref{fig:feature_space}(a)); in that of \ourmodel{}, which adds MPM, scene context, identity context, and LoRA to the base, most form compact, separate clusters (b), and the 1-NN error drops from 6.25\% to 2.93\%.
Group context leaves the self embeddings unchanged and appends the companion segments, which lower the 1-NN error to 2.02\% (c).
The group terms are mostly large at the true match and close to 0 at the wrong match that the self term ranks highest (d): their medians average 0.151 and 0.011.
Group context thus turns the \mbox{rank-1} detection from a wrong to a true match for 70.8 of the 2,057 queries on average and from a true to a wrong match for 27.0; on the base, the numbers are 116.0 and 24.0 (e).

\subsection{Efficiency}\label{sec:exp_efficiency}

In \cref{tab:efficiency}, \ourmodel{} has 254.0~M parameters and 2,333.9~G multiply--accumulate operations (MACs) per PRW test frame, the second most in the table after DiffPS~\cite{DiffPS} (970.9~M and 9,406.4~G).
The cost lies in the backbone: $\sim$215~M parameters belong to the frozen 17-block part of DINOv3-L, and the four modules account for 13.7~M parameters and $\sim$1\% of the MACs (without them, the model has 240.3~M and 2,310.0~G).
Under the setup of \cref{sec:exp_impl}, a PRW test frame takes 36.9~ms with a peak memory of 1.14~GB, against 39.9~ms and 1.28~GB for SEAS~\cite{SEAS} and 397.6~ms and 21.36~GB for DiffPS~\cite{DiffPS}, the two previous methods with the highest PRW mAP in the table.
The fastest previous methods, DMRNet~\cite{DMRNet} and SPNet~\cite{SPNet}, take 15.8 and 15.9~ms at 46.9 and 58.9 PRW mAP.
A training iteration with 3~frames takes 0.269~s with a peak memory of 16.04~GB, and the full PRW training $\sim$1.9~hours, against 0.191~s, 9.81~GB, and $\sim$1.3~hours for \ourmodel{}\beforelora{} ($D{=}0$); \cref{tab:lora} gives the training cost of each $D$.
For tighter budgets, the smaller backbones of \cref{tab:backbone} apply: with DINOv3-S, \ourmodel{} reaches 65.62 mAP on PRW with 20~M parameters and 11.7~ms per frame, both below all previous methods of \cref{tab:efficiency}.

\subsection{Qualitative Results}\label{sec:exp_qual}

\cref{fig:qual} shows three PRW queries with the top-3 gallery detections ranked by \ourmodelconf{} and by \ourmodel{} without and with group context; from top to bottom, the query is fully visible, truncated by the frame border, and partly occluded.
\begin{table}[!t]
\setlength\tabcolsep{0.6mm}
\scriptsize
\centering
\caption{\textbf{Efficiency.} Costs measured by us: Params include frozen backbones; MACs, time, and peak memory at each method's own input size and precision; \ourmodelconf{}: released weights, re-evaluated; backbones, mAP, $^{\dagger}$, and $^{\ddagger}$ as in~\cref{tab:sota}}
\label{tab:efficiency}
\begin{tabular*}{\columnwidth}{@{\extracolsep{\fill}}lN{254.0}N{2,333.9}cccc@{}}
\toprule
Method & \multicolumn{1}{c}{\makecell{Params\\(M)}} & \multicolumn{1}{c}{\makecell{MACs\\(G)}} & \makecell{Infer.\\(ms/frame)} & \makecell{Mem.\\(GB)} & \makecell{CUHK-SYSU\\mAP} & \makecell{PRW\\mAP} \\
\midrule
NAE~\cite{NAE}                         & 33.4 & 376.1 & 22.0 & 1.01 & 91.5 & 43.3 \\
AlignPS~\cite{AlignPS}                 & 42.2 & 281.8 & 16.1 & 0.99 & 93.1 & 45.9 \\
AlignPS+~\cite{AlignPS}                & 43.0 & 286.7 & 18.4 & 0.99 & 94.0 & 46.1 \\
SeqNet~\cite{SeqNet}                   & 48.4 & 379.2 & 23.2 & 1.06 & 93.8 & 46.7 \\
DMRNet~\cite{DMRNet}                   & 62.5 & 272.2 & 15.8 & 0.57 & 93.2 & 46.9 \\
COAT~\cite{COAT}                       & 37.0 & 302.1 & 31.2 & 2.17 & 94.2 & 53.3 \\
PSTR~\cite{PSTR}                       & 29.9 & 206.4 & 31.8 & 0.94 & 95.2 & 56.5 \\
ROI-AlignPS~\cite{ROI-AlignPS}         & 57.5 & 285.5 & 17.1 & 1.10 & 95.4 & 51.6 \\
SAT~\cite{SAT}                         & 34.3 & 386.5 & 36.6 & 2.20 & 94.4 & 54.5 \\
SeqNeXt~\cite{GFN}                     & 119.0 & 783.4 & 18.7 & 1.11 & 96.1 & 57.6 \\
SeqNeXt+GFN$^{\ddagger}$~\cite{GFN}    & 148.0 & 804.9 & 19.2 & 1.27 & 96.4 & 58.3 \\
AMPN$^{\dagger}$~\cite{AMPN}           & 50.9 & 452.0 & 30.6 & 1.41 & 95.2 & 52.4 \\
SEAS~\cite{SEAS}                       & 140.4 & 819.1 & 39.9 & 1.28 & 97.1 & 60.5 \\
SPNet~\cite{SPNet}                     & 192.4 & 630.8 & 15.9 & 4.27 & 95.9 & 58.9 \\
DiffPS~\cite{DiffPS}                   & 970.9 & 9,406.4 & 397.6 & 21.36 & 97.8 & 62.0 \\
\midrule
\ourmodelconf{}~\cite{GLCNet} & 54.0 & 406.1 & 24.1 & 1.08 & 95.6 & 47.0 \\
\textbf{\ourmodel{}}          & 254.0 & 2,333.9 & 36.9 & 1.14 & 98.5 & 75.9 \\
\bottomrule
\end{tabular*}
\end{table}
The two rankings of \ourmodel{} use the same model, detections, and features, and differ only in the group terms of \cref{eq:similarity}.
\begin{figure*}[!t]
\centering
\includegraphics[width=\linewidth]{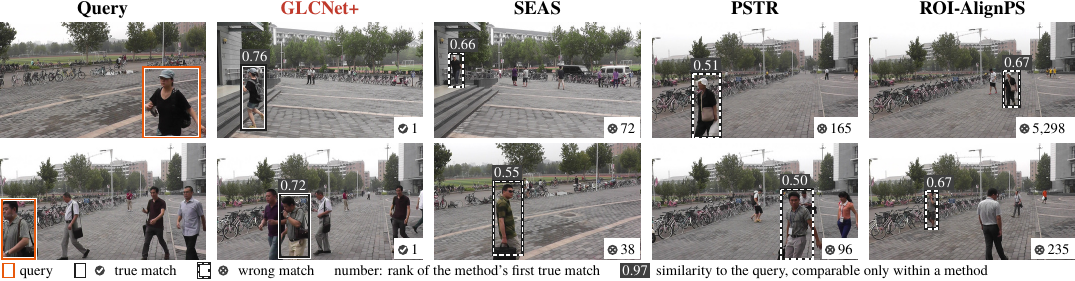}
\caption{\textbf{Comparison with other methods on PRW~\cite{PRW}.}
Rank-1 gallery detections for two queries (SEAS retrained with its released code; PSTR and ROI-AlignPS from their released weights). Similarity: \cref{eq:similarity} for \ourmodel{}, cosine of their embeddings for the others.}
\label{fig:qual_comparison}
\end{figure*}
In all three rows, another person ranks first without the group terms, and the first true match falls to ranks 4, 15, and 13; with them, the \mbox{rank-1} detection is a true match, in a frame that shares companions with the query frame.
\begin{table}[!t]
\centering
\caption{\textbf{Group context on other models.} Change in mAP and top-1 (\%) relative to SeqNet and COAT without CBGM~\cite{SeqNet}; group context is attached at test time to the released models}
\label{tab:group_other_models}
\scriptsize
\setlength{\tabcolsep}{2pt}
\begin{tabularx}{\columnwidth}{@{}X cccN{$-$0.21}@{}}
\toprule
 & \multicolumn{2}{c}{PRW} & \grouplast{2}{CUHK-SYSU} \\
\cmidrule(lr){2-3}\cmidrule(l){4-5}
Method & $\Delta$mAP & $\Delta$top-1 & $\Delta$mAP & \multicolumn{1}{c@{}}{$\Delta$top-1} \\
\midrule
\multicolumn{5}{@{}l}{\textit{Our group context attached}} \\
SeqNet & $+$4.11 & $+$5.79 & $+$0.89 & $+$1.41 \\
COAT & $+$2.82 & $+$3.89 & $+$0.65 & $+$1.10 \\
\midrule
\multicolumn{5}{@{}l}{\textit{CBGM attached, as reported in~\cite{SeqNet,COAT}}} \\
SeqNet & $+$0.9 & $+$4.2 & $+$1.0 & $+$1.1 \\
COAT & $+$0.7 & $+$1.7 & $+$0.6 & $+$0.5 \\
\midrule
\multicolumn{5}{@{}l}{\textit{Companions from another frame}} \\
SeqNet & $-$1.31 & $-$2.77 & $-$0.06 & 0.00 \\
COAT & $-$0.30 & $-$0.53 & $-$0.15 & $-$0.21 \\
\bottomrule
\end{tabularx}
\end{table}
The first row is the query of \cref{fig:challenge_and_solution}, with its look-alike in the same white shirt and black trousers; in the second, the group terms move the wrong \mbox{rank-1} person only from 0.64 to 0.65, and two true matches rise above it; in the third, a railing and a man in uniform hide part of the query, a woman in a similar dark top and black skirt ranks first without the group terms, and the man is also in the frame of the true match.
\ourmodelconf{}, evaluated with its released weights, places the first true match at ranks 1, 131, and 99.

On PRW, 70.8 queries lose their true match at rank 1 without the group terms and 527.8 without the part terms of~\cref{eq:decomposition}, while 27.0 and 15.5 others gain one.
Counts are means over four models (on PRW, those of the w/o~group row of \cref{tab:final_leave_one_out}; its other variants are retrained); \cref{tab:group_other_models} attaches group context to two other models.
The group terms matter most when another person covers the query: of the 49 queries whose box is at least half covered by another GT box, the \mbox{rank-1} detection is a true match for 39.0 with the group terms and for 34.3 without them, against 1,912.5 and 1,873.5 of the other 2,008.
On PRW, leaving out the scene term changes whether the \mbox{rank-1} detection is a true match for only 8.3 queries (3.5 lose a true match and 4.8 gain one); \cref{tab:final_leave_one_out} shows the effect of scene context on \ourdataset{}.
On \ourdataset{}, 33.0 queries lose their true match at rank 1 without the scene term, while 7.8 others gain one.

\cref{fig:qual_comparison} compares \ourmodel{} with SEAS~\cite{SEAS}, PSTR~\cite{PSTR}, and ROI-AlignPS~\cite{ROI-AlignPS}, in decreasing order of their PRW mAP in \cref{tab:sota}, on two PRW queries; for each method, it shows the \mbox{rank-1} gallery detection in its full frame and the rank of the first true match.
The queries are drawn from those for which the \mbox{rank-1} detection of \ourmodel{} is a true match and the first true match of each of the other methods ranks lower than that of the method before it.
Without its part terms, \ourmodel{} loses the \mbox{rank-1} true match of the first query, and without its group terms, that of the second.
For the first query, a woman in a cap and a black top, the other methods rank people in a dark top and a cap or hat first; \ourmodel{} finds her from the side in another camera, and without the part terms, its first true match falls to rank~674.
For the second, a man, the other methods rank men in a striped, checked, or gray shirt first; \ourmodel{} finds him shortly before in the same camera with three of the same companions, and without the group terms, its first true match falls to rank~6.
The supplementary material compares the same methods on two more PRW queries, on \ourdataset{}, and on CUHK-SYSU~\cite{OIM}.

\section{Applications}\label{sec:applications}

The design of \ourmodel{} suggests three potential applications; the last one is measured here.
For use on new data, the trained models\footnote{\url{https://huggingface.co/collections/ZhengPeng7/glcnet-plus}} and an online demo\footnote{\url{https://huggingface.co/spaces/ZhengPeng7/needle-in-the-crowd}} are released along with the code.

\begin{figure}[!t]
\centering
\includegraphics[width=\linewidth]{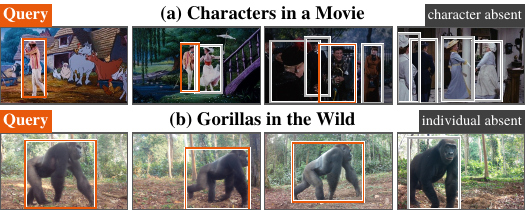}
\caption{\textbf{Two potential applications.}
(a)~A movie of \ourdataset{}; (b)~camera-trap videos of Gorilla-SPAC-Wild~\cite{GorillaWatch} (CC~BY~4.0, cropped).
Identities and boxes are those released with the datasets, not outputs of \ourmodel{}; orange: the query's identity; light gray: others.}
\label{fig:app}
\end{figure}

\textbf{Person-centric video retrieval.}
Movies, series, and other long videos are searched and browsed by who appears in them: retrieving every shot of a character (\cref{fig:app}(a)), indexing the cast, or navigating a video by person.
\ourdataset{}, whose frames come from movies~\cite{MovieNet}, covers this setting for a collection of movies (\cref{sec:dataset}); there, scene context, the module that acts mainly on it, helps to tell the scene of the query frame from those of other movies (\cref{sec:exp_scene}).

\textbf{Individual animals in the wild.}
Camera-trap and patrol footage is searched for the same individual animal across sightings (\cref{fig:app}(b)), a task for which the decomposition of \ourmodel{} suggests counterparts: the habitat for scene context, the herd or troop for group context, and body regions with their coat patterns and markings for MPM.
They remain untested: \ourmodel{} has not been evaluated on animal data.

\textbf{A test-time component for other models.}
Group context needs only the prototype table left by training and the detections of the frame (\cref{sec:group}).
It can thus be attached at test time to other person search models that learn a prototype table with OIM~\cite{OIM}, without retraining them.
\Cref{tab:group_other_models} attaches it in this way to the released SeqNet~\cite{SeqNet} and COAT~\cite{COAT} models, with the constants of \ourmodel{} unchanged: the identity subspace comes from the prototype table of each model and the companions from its own detections.
Group context raises the mAP and the top-1 of both models on both benchmarks; when each box instead takes its companions from another, randomly chosen frame, the gain is lost.
On PRW, our group context adds 4.11 and 2.82 mAP to SeqNet and COAT, four to five times the gains reported for CBGM (0.9 and 0.7; second block); on CUHK-SYSU, the gains are similar.
For SeqNet on PRW, MI$^3$C~\cite{MI3C} reports gains of 1.4 mAP and 5.9 top-1 for its ranking; ours are 4.11 and 5.79.

\section{Limitations}\label{sec:limitations}

\begin{figure}[!t]
\centering
\includegraphics[width=\linewidth]{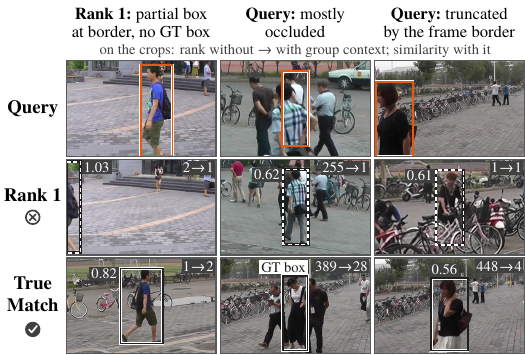}
\caption{\textbf{Failure cases on PRW~\cite{PRW}.}
Rank~1 of \ourmodel{} with group context and a true match for three queries.
In the middle column, the true match shown is a GT box of the query identity; the ranks beside it are those of the first true match.}
\label{fig:failure}
\end{figure}

\textbf{Failure cases.}
\cref{fig:failure} shows three failures on PRW.
In the first, a partial box of the query person at the frame border, which matches no GT box and so counts as an error, ranks first with group context: companions are the other detections of a frame, so a box covering only part of a person still receives that frame's group terms.
In the other two, the query is mostly occluded by another person, who then ranks first, or truncated by the frame border; group context moves the true match up but, unlike for the queries of \cref{fig:qual}, not~to~rank~1.

\textbf{Context depends on the dataset.}
On PRW, scene context changes the mAP by $-1.49$ on the base and does not raise it in \ourmodel{}\beforelora{}; group context lowers the mAP on \ourdataset{} in \cref{tab:ablation_modules}(a) and (b); and identity context lowers it on CUHK-SYSU in (a) and does not raise it in (b) (\cref{sec:exp_modules}).
\cref{sec:exp_scene} relates the first to the fixed cameras of PRW; for the second, $\sim$47\% of the query frames of \ourdataset{} hold a single GT box, against $\sim$6\% on PRW, which limits what group context can add there but does not explain the drop; for the third, CUHK-SYSU has few training frames per identity (\cref{sec:exp_identity}).
Scene context favors candidates whose frame resembles the query frame.
Where it helps most, on \ourdataset{}, 84\% of the positive boxes but only 0.6\% of the distractor frames come from the query's movie (\cref{sec:dataset}), so a frame-level cue can tell the two apart; it lowers the mAP when the distractor frames also come from the query's movie (\cref{sec:exp_scene}).
\ourmodel{} applies one fixed configuration of all modules to every benchmark; selecting the context to use from the data or the scene remains an open question.
On \ourdataset{}, all ablations use the $N{=}10$ split; the $N{=}50$ and $N{=}100$ splits of \cref{tab:dataset} are not evaluated.

\textbf{Computational cost.}
\ourmodel{} has several times the parameters and MACs of most previous methods in \cref{tab:efficiency}, and the smaller backbones of \cref{tab:backbone} trade accuracy for cost (\cref{sec:exp_efficiency}).

\section{Conclusion}\label{sec:conclusion}

We have revisited the person search framework on a frozen foundation model under the view that a box bounds the detection target but not the evidence about identity.
\ourmodel{} uses the context around the box and the detail inside it to extend the identity embedding of each person: scene context, group context, and MPM each add descriptors to it, and identity context trains the identity embedding against memories of the training identities.
The four modules raise the PRW mAP of a frozen DINOv3-L backbone with a two-stage detection head and one pooled embedding from 56.28 to 73.33 (\ourmodel{}\beforelora{}), and \ourmodel{} leads the methods compared on PRW, CUHK-SYSU, and \ourdataset{}.
Context can be used without being trained for: group context adds no learnable parameters and no loss, and is computed at test time from embeddings and prototypes the model already has.
The later blocks of a pre-trained transformer can serve at the instance level: continued on box tokens, they account for most of MPM's gain.
How much each form of context contributes depends on the benchmark; selecting the context a domain rewards remains open.

\bibliographystyle{IEEEtran}
\bibliography{main}

\begin{IEEEbiography}[{\includegraphics[width=1in,height=1.25in,clip,keepaspectratio]{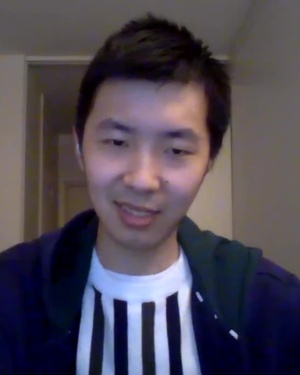}}]{Peng Zheng}
received the M.Sc. degree in ICT Innovation (Visual Computing and Communication) from Aalto University, Finland, and the University of Trento, Italy, in 2023. He is currently working toward the Ph.D. degree with the Multimedia and Human Understanding Group (MHUG), University of Trento, Italy. He was a research intern with the Inception Institute of Artificial Intelligence (IIAI) from 2021 to 2022, a research assistant with MBZUAI in 2022, and a research intern with Alibaba Group in 2023. He is the author of the open-source BiRefNet series for high-resolution segmentation, with more than 30 million downloads on Hugging Face. He serves as a reviewer for journals and conferences including IEEE TPAMI, IJCV, TIP, CVPR, ICCV, ECCV, and NeurIPS. His research interests include computer vision and machine learning.
\end{IEEEbiography}

\begin{IEEEbiography}[{\includegraphics[width=1in,height=1.25in,clip,keepaspectratio]{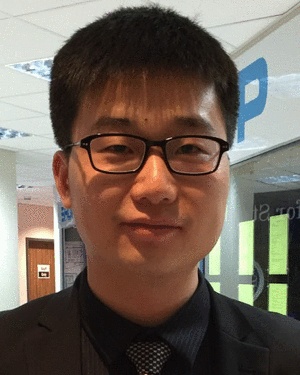}}]{Jie Qin}
(Member, IEEE) received the B.E. and Ph.D. degrees from Beihang University, China, in 2011 and 2017, respectively. He is currently a full professor with the Nanjing University of Aeronautics and Astronautics, China. He has authored or coauthored more than 100 papers in top-tier journals and conferences, including IEEE Transactions on Pattern Analysis and Machine Intelligence, International Journal of Computer Vision, CVPR, ICCV, ECCV, AAAI, IJCAI, and NeurIPS. His research interests include computer vision and machine learning. He is serving or has served as a senior PC member for AAAI and IJCAI, program chair for ECCV Workshop, area chair for ICML, NeurIPS, ICLR, ACM MM, ECAI, IJCB, and PRCV, guest editor for International Journal of Computer Vision, and associate editor for Neural Networks and IEEE Transactions on Image Processing.
\end{IEEEbiography}

\begin{IEEEbiography}[{\includegraphics[width=1in,height=1.25in,clip,keepaspectratio]{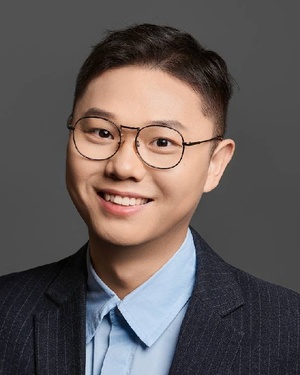}}]{Yichao Yan}
is an Associate Professor and Ph.D. supervisor at Shanghai Jiao Tong University. He received his B.S. and Ph.D. from Shanghai Jiao Tong University and M.S. from \'{E}cole Centrale de Lyon. His research focuses on computer vision, digital humans, generative AI, and embodied intelligence.
\end{IEEEbiography}

\begin{IEEEbiography}[{\includegraphics[width=1in,height=1.25in,clip,keepaspectratio]{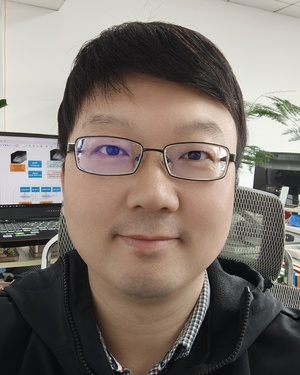}}]{Xiaogang Cheng}
is an Associate Professor of Signal and Information Processing at Nanjing University of Posts and Telecommunications. He graduated from Southeast University and Nanjing University, and received his Ph.D. degree. He serves as Director of the Institute of Flexible Intelligence at Nanjing University of Posts and Telecommunications, and his research mainly focuses on computer vision and its applications. He was selected for the Provincial Hundred Talents Program and won the Third Prize of the Ministry of Public Security Science and Technology Award in China. He is an Executive Committee Member of the CCF Computing Law Committee and a Distinguished Expert of the Key Open Laboratory of Traffic Meteorology, China Meteorological Administration.
\end{IEEEbiography}

\begin{IEEEbiography}[{\includegraphics[width=1in,height=1.25in,clip,keepaspectratio]{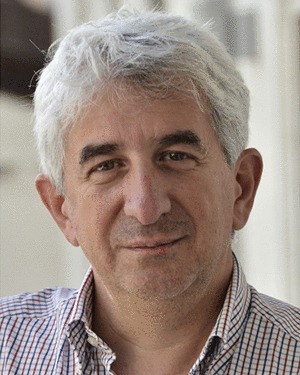}}]{Nicu Sebe}
is a Professor at the University of Trento, Italy, leading the research in the areas of multimedia information retrieval and human behavior understanding as the leader of the Multimedia and Human Understanding Group (MHUG). He was a Program Chair of ACM Multimedia 2011 and 2007, ECCV 2016, ICCV 2017, and ICPR 2020. He is a Program Chair of CVPR 2027 and a General Chair of ACM MM 2027 and ECCV 2028. He is the co-editor in chief of Computer Vision and Image Understanding. He is a senior member of IEEE and ACM and a fellow of IAPR and ELLIS.
\end{IEEEbiography}

\vfill

\end{document}